\documentclass{article}
\usepackage{iclr2027_conference,times}

\usepackage{amsmath,amsfonts,bm}

\def\eqref#1{equation~\ref{#1}}

\def\1{\bm{1}}

\DeclareMathAlphabet{\mathsfit}{\encodingdefault}{\sfdefault}{m}{sl}
\SetMathAlphabet{\mathsfit}{bold}{\encodingdefault}{\sfdefault}{bx}{n}

\usepackage{hyperref}
\usepackage{url}
\usepackage{booktabs}
\usepackage{graphicx}
\usepackage{float}
\usepackage{placeins}

\title{A Concept-Based Interpretability Benchmark for Pathology Foundation Models}

\author{%
Xinhe Zhang$^{1,2}$, Bojan Karla\v{s}$^{2,3}$, Minjun Kim$^{2,4}$, Arnau Marin-Llobet$^{1}$, Pengfei Jin$^{2}$, \\
\bf Yichen Wu$^{2}$, Na Li$^{1}$\thanks{Equal supervision.}, Yevgeniy Semenov$^{2}$\footnotemark[1], and Quanzheng Li$^{2}$\footnotemark[1] \\[0.6ex]
{\normalfont\small $^{1}$Harvard University \quad $^{2}$Massachusetts General Hospital and Harvard Medical School} \\
{\normalfont\small $^{3}$Broad Institute \quad $^{4}$Seoul National University}
}

\def\preprint{}
\iclrfinalcopy
\usepackage{xcolor}
\definecolor{revblue}{RGB}{0,70,200}
\newif\ifshowrev \showrevfalse
\newcommand{\rev}[1]{\ifshowrev\textcolor{revblue}{#1}\else#1\fi}
\newenvironment{revblock}{\ifshowrev\color{revblue}\fi}{}
\newlength{\revsep}
\newlength{\revrule}
\newcommand{\revfig}[1]{\ifshowrev
  {\setlength{\fboxsep}{\revsep}\setlength{\fboxrule}{\revrule}\fcolorbox{revblue}{white}{#1}}%
  \else #1\fi}
\definecolor{vthred}{RGB}{200,0,0}  
\newcommand{\vth}[1]{\ifshowrev\textcolor{vthred}{#1}\else#1\fi}
\newcommand{\vthfig}[1]{\ifshowrev
  {\setlength{\fboxsep}{\revsep}\setlength{\fboxrule}{\revrule}\fcolorbox{vthred}{white}{#1}}%
  \else #1\fi}
\newcommand{\revfigwidth}{\dimexpr\textwidth-2\revsep-2\revrule\relax}
\usepackage{multirow}

\begin{document}

\maketitle
\ifdefined\preprint\lhead{Preprint, accepted to ICLR 2027}\fi

\begingroup
\renewcommand\thefootnote{}%
\footnotetext{Project page: \url{https://xinhez.github.io/pace/}}%
\addtocounter{footnote}{-1}%
\endgroup

\begin{abstract}
Pathology foundation models are usually compared by downstream accuracy, which can hide
differences in what their representations encode and what downstream predictors use. Existing
concept-based methods often use concepts or explanations that depend on the model being
analysed, which makes direct cross-model comparison difficult. We introduce a model-independent
framework that compares foundation models using the same predefined pathology concepts. We
derive 23 morphology factors from structured pathology reporting standards and ground them in
$9{,}672$ caption-asserted factor--panel examples from $4{,}586$ open-access articles. Using
factor-specific probes on \rev{21} frozen encoders\rev{, comparing vision-only and vision--language models}, we measure factor accessibility, or how well each
factor can be linearly recovered from a representation. Encoders differ in both overall
accessibility and their factor-level profiles, and models with similar overall accessibility
can differ substantially in which factors are most accessible. We then remove factor-associated
information using the corresponding factor directions and measure factor sensitivity, or how
much downstream performance changes after removal. \rev{Across nine melanoma and colorectal prediction settings,} accessibility is only
weakly related to sensitivity, and sensitivity patterns are consistent across retraining but
differ across encoders and tasks. \rev{Finally, we build a factor concept bottleneck that
predicts from the 23 factor scores alone, allowing each prediction to be inspected as a sum
of named factor contributions.} Our
framework therefore provides a common concept space for comparing both what foundation models
represent and what factor-associated information downstream predictors are sensitive to,
turning concept-based interpretability into a tool for comparative foundation-model analysis.
\end{abstract}

\section{Introduction}
\label{sec:intro}

Pathology foundation models are increasingly used as general-purpose representations for
downstream tasks and are compared by training a predictor on top of each
representation and measuring task performance \citep{neidlinger2025benchmarking}. Downstream
accuracy does not reveal which pathology-relevant information is accessible in each
representation: two encoders can reach similar accuracy while making different information
accessible, and similar downstream performance can rely on different information. We
therefore compare encoders using the same predefined morphology factors.

\begin{figure}[tbp]
\centering
\includegraphics[width=\textwidth]{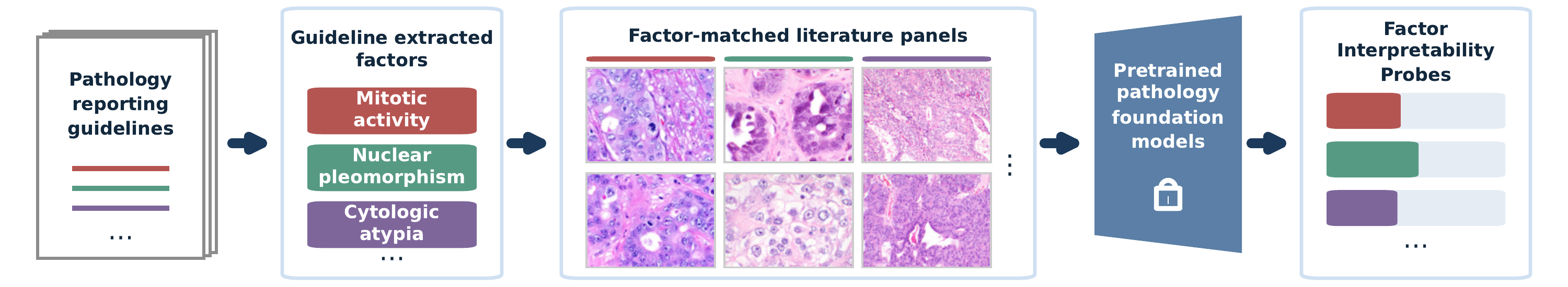}
\caption{The benchmark pipeline.}
\label{fig:pipeline}
\end{figure}

We address this problem with a model-independent concept space defined before any foundation
model is analysed. Structured pathology reporting standards from the International
Collaboration on Cancer Reporting (ICCR) and the Royal College of Pathologists (RCPath)
\citep{iccr_datasets,rcpath_datasets} provide a natural source of such concepts, specifying
morphological findings such as mitotic activity, nuclear pleomorphism, tumour budding and
lymphovascular invasion. Because these factors are defined by pathology practice rather than
by a particular model, the same concepts can be used to compare encoders with different
architectures, feature dimensions and pretraining objectives. Reporting standards define the
concepts but supply no image examples, so we ground these factors in open-access scientific
figures whose captions describe the corresponding morphology, producing visual supervision
for 23 factors (Figure~\ref{fig:pipeline}).

This benchmark lets us measure \textbf{factor accessibility}: how well each morphology
factor can be linearly recovered from a frozen encoder. Applying the same factor-specific probes to \rev{21 pathology and general-purpose encoders, including 16 vision-only and 5
vision--language models,} reveals substantial differences not only in
overall morphology accessibility, but also in which factors individual encoders make
accessible. Models with nearly identical aggregate accessibility can have different factor-level
profiles. The benchmark reveals factor-level differences between
encoders that are not visible from downstream performance alone.

Accessibility does not tell us whether a downstream predictor uses the accessible
information. We therefore use the corresponding factor directions to intervene on trained
downstream models: for each factor, we remove information along its learned linear
direction and measure the resulting change in downstream performance. We call this
\textbf{factor sensitivity}. \rev{Across nine melanoma and colorectal prediction settings,
accessibility is only weakly related to sensitivity,} and sensitivity profiles change with both the encoder and the
downstream task while remaining reproducible across retraining. What a foundation model
represents and what a downstream predictor uses are therefore distinct properties. Using the
same externally defined factor space for both probing and intervention lets us measure both
within a single framework.

\begin{revblock}
The same factors also let us make the prediction process explicit. We introduce a factor concept bottleneck (FCB) that predicts using only the 23 factor scores, so each prediction logit decomposes into named factor contributions. This allows us to inspect which factor scores support or oppose an individual prediction and how their contributions vary across tasks.
\end{revblock}

Our contributions are:

\begin{enumerate}
    \item \textbf{A model-independent semantic benchmark for pathology foundation models.}
    We derive 23 morphology factors from structured pathology reporting standards and ground
    them in panel-level examples from open-access scientific literature, providing the same
    externally defined concept space for heterogeneous encoders.
    \item \textbf{A factor-level characterization of foundation-model representations.}
    Using the same probe protocol across \rev{21} frozen encoders, we show that models differ not only in
    overall morphology accessibility but also in their factor-specific representation
    profiles, including models with similar aggregate performance.
    \item \textbf{A shared concept space for connecting representation content to downstream
    use.} We use the corresponding factor directions for downstream interventions and show that
    accessibility and sensitivity are distinct: which factor-associated information a
    predictor is sensitive to varies with both the encoder and the downstream task.
    \item \rev{\textbf{Interpretable prediction through a factor concept bottleneck.}
    We restrict prediction to the 23 factor scores, allowing each prediction logit
    to be decomposed into named factor contributions.}
\end{enumerate}

\section{Related work}

\paragraph{Concept-based interpretability.}
Concept-based methods explain model representations using human-interpretable variables.
Existing approaches define concepts from manually collected examples \citep{kim2018tcav},
supervised concept bottlenecks \citep{koh2020cbm}, language-aligned
representations \citep{yuksekgonul2023posthoc}, or concepts
discovered automatically from model activations \citep{ghorbani2019ace}. These approaches may use concepts that depend on the
model, the supervision source, or the representation type: manually defined concept sets are
difficult to scale, language-based approaches require compatible multimodal representations,
and discovered concepts can differ from one model to another. We instead use a fixed concept factor set extracted from pathology reporting
standards and ground those concepts with visual examples from the scientific literature.
This gives us the same externally
defined factors for every encoder, independent of model architecture or pretraining
objective. \rev{We also use the same factors to build a concept bottleneck
\citep{koh2020cbm} for slide-level prediction (Section~\ref{sec:fcb}).}

\paragraph{Interpreting pathology models.}
Prior work in computational pathology has explained models through pathologist-defined
morphological features \citep{gamble2021breast}, language-aligned concepts
\citep{kapse2025gecko,scope2026}, and latent directions
discovered within pathology representations \citep{kim2026picasso}. These approaches can
reveal meaningful morphology in individual models, but the interpretation is often tied to a
particular model, task, or source of supervision. That makes cross-model comparison
difficult, because differences in the explanations may come from differences in the concept
space itself. Our approach fixes the morphology factors before analysing any model and
learns the corresponding factor directions separately within each encoder. This lets us
compare vision-only \rev{and vision--language} pathology models with different architectures, feature dimensions, and
pretraining strategies using the same semantic reference points.

\paragraph{Evaluating pathology foundation models.}
Pathology foundation models are compared through downstream task performance
\citep{neidlinger2025benchmarking} or global properties of their representations, such as
robustness \citep{dejong2025unrobust} or representational similarity
\citep{mishra2026comparing}. These evaluations tell us whether one model performs better
than another, or whether two representations are globally similar, but they do not tell us
what pathology-related information is accessible in each representation. A task-level score
can therefore hide meaningful representational differences between models with similar
performance. We address this by evaluating encoders along the same set of morphology
factors, producing an interpretable profile of which factors are more or less accessible. We
then use the same factors to intervene on downstream representations, allowing us to connect
differences in representation content to differences in downstream model behavior.

\section{Constructing the morphology benchmark}
\label{sec:data}

We construct the benchmark by grounding morphology factors from structured pathology
reporting standards in examples from the scientific literature. We first derive a
model-independent set of histologically assessable factors, then retrieve open-access
figures that describe those factors, split compound figures into panels, and pair each panel
with its corresponding subcaption. This yields 11{,}564 matched panel--caption pairs across
35 candidate factors from 5{,}932 articles. After applying the benchmark inclusion criteria,
we retain 23 factors with 8{,}875 present and 797 absent factor--panel examples from
4{,}586 articles.

\subsection{Deriving the morphology factors}
\label{app:vocab_ref}

We collect 75 ICCR cancer dataset documents \citep{iccr_datasets} and 91 RCPath reporting
proformas \citep{rcpath_datasets}. We normalize their reporting elements into
histologically assessable factors by merging synonymous entries and removing
administrative, non-histologic, and non-visual elements.

The resulting factor set spans cellular morphology, invasion and spread, architecture,
tissue state, and host or inflammatory response. Examples include mitotic activity, nuclear
pleomorphism, tumour budding, lymphovascular invasion, tumour necrosis, and inflammatory
infiltrate. Additional construction and exclusion rules are provided in
Appendix~\ref{app:vocab}.

\subsection{Grounding factors in scientific figures}
\label{sec:matching_ref}

Terminology in reporting standards does not always match the language used in scientific
figure captions. We therefore define factor-specific search terms and use them to
retrieve candidate figures from open-access articles. Because figures frequently contain
multiple panels showing different findings, we split compound figures into individual
panels and pair each panel with its corresponding subcaption.

For each candidate factor--panel pair, we classify the subcaption as asserting that the
morphology is \textbf{present}, \textbf{absent}, or not usable for that factor \rev{(Appendix
Figure~\ref{fig:pipelineexamples})}. We retain
high-confidence present and absent examples for the benchmark. Full retrieval and
assertion-labelling details are provided in Appendix~\ref{app:data}.

\begin{table}[htbp]
\caption{Retained supervision per benchmark factor; labelled = present + absent.}
\label{tab:vocab}
\centering
\small
\begin{tabular}{@{}llrrr@{}}
\toprule
\textbf{Group} & \textbf{Factor} & \textbf{Present} & \textbf{Absent} & \textbf{Labelled examples} \\
\midrule
Cellular morphology & cytologic atypia & 1{,}849 & 272 & 2{,}121 \\
 & mitotic activity & 1{,}085 & 149 & 1{,}234 \\
 & nuclear pleomorphism & 753 & 35 & 788 \\
 & sarcomatoid features & 146 & 5 & 151 \\
Invasion and spread & invasive component & 765 & 33 & 798 \\
 & dysplasia & 316 & 45 & 361 \\
 & in-situ component & 228 & 1 & 229 \\
 & lymphovascular invasion & 185 & 31 & 216 \\
 & perineural invasion & 110 & 19 & 129 \\
 & nodal metastasis & 103 & 3 & 106 \\
Architecture & solid & 367 & 0 & 367 \\
 & papillary & 333 & 4 & 337 \\
 & cribriform & 203 & 3 & 206 \\
 & trabecular & 184 & 0 & 184 \\
 & infiltrative growth & 179 & 3 & 182 \\
 & tumour budding & 106 & 10 & 116 \\
Tissue state & tumour necrosis & 594 & 60 & 654 \\
 & histologic calcification & 324 & 10 & 334 \\
 & ulceration & 264 & 13 & 277 \\
Host and inflammatory & vasculitis & 268 & 78 & 346 \\
 & inflammatory infiltrate & 196 & 9 & 205 \\
 & tumour-infiltrating lymphocytes & 166 & 9 & 175 \\
 & interstitial inflammation & 151 & 5 & 156 \\
\bottomrule
\end{tabular}
\end{table}

\begin{figure}[tb]
\centering
\revfig{\includegraphics[width=\revfigwidth]{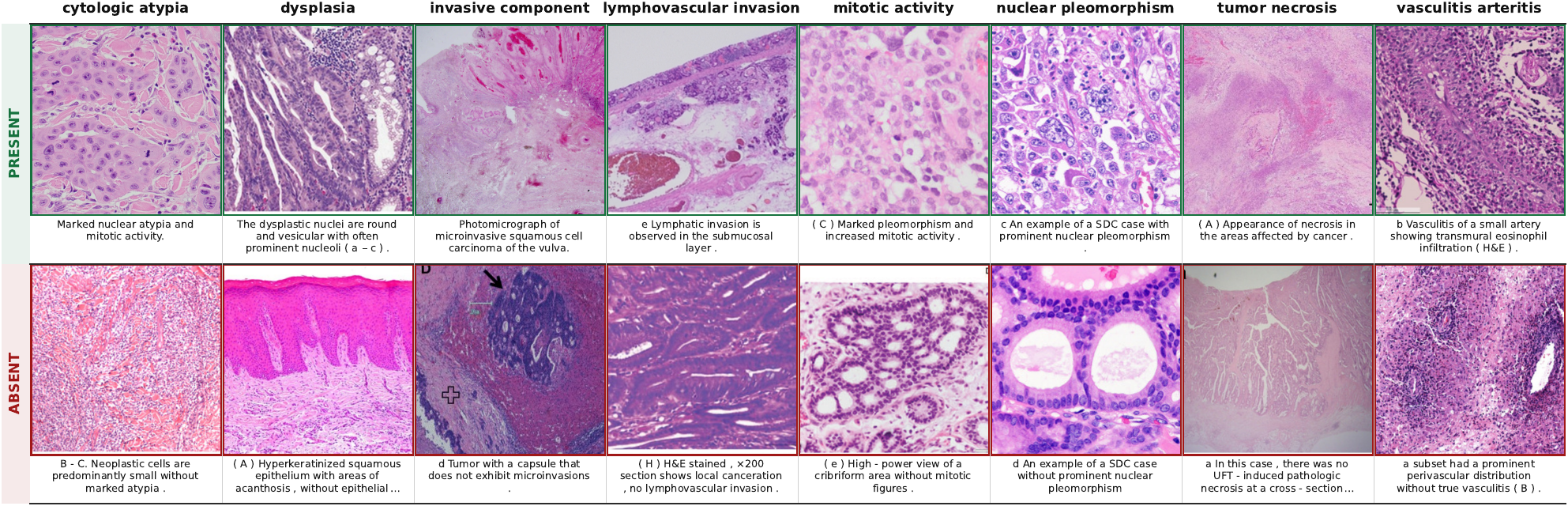}}
\caption{\rev{One panel--caption pair per polarity factor, asserted (top) and denied (bottom).}}
\label{fig:polarityexamples}
\end{figure}

\subsection{Benchmark composition and validation}
\label{sec:scale_ref}

After literature matching and assertion labelling, we retain 23 factors with sufficient
supervision for evaluation (Table~\ref{tab:vocab}). The benchmark contains 8{,}875 present
and 797 absent factor--panel examples from 4{,}586 articles. Eight factors contain
sufficient explicitly absent examples to support direct present-versus-absent evaluation.
\rev{Figure~\ref{fig:polarityexamples} shows one asserted and one denied example for each of
these eight factors.}

We audit 1{,}000 automatically assigned factor--caption labels using a different model
family. Caption--label agreement is $99.1\%$ after reweighting to the benchmark composition, including
$99.3\%$ for present assertions and $97.0\%$ for absent assertions. Most disagreements
arise from ambiguous captions rather than incorrect factor assignment. Additional validation
is provided in Appendix~\ref{app:validation}. \rev{A human audit of $4{,}000$ judgments
across six stages of the pipeline agrees with its decisions in $95$--$100\%$ of cases
(Appendix~\ref{app:humanaudit}).}

\section{Characterizing morphology representations across foundation models}
\label{sec:probe}

We use the benchmark to measure \textbf{factor accessibility}: how well each morphology
factor can be linearly recovered from a frozen encoder. We evaluate \rev{21} frozen encoders\rev{: sixteen vision-only models}
\citep{chen2024uni, vorontsov2024virchow, zimmermann2024virchow2, xu2024gigapath, saillard2024hoptimus, karasikov2025midnight, filiot2023scaling, filiot2024phikonv2, kaiko2024towards, kang2023benchmarking, simeoni2025dinov3, he2016deep} \rev{and five vision--language models \citep{lu2024conch, ding2025titan,
huang2023plip, zhang2023biomedclip, radford2021clip}}
using the same probe protocol across models. We fit a separate logistic-regression probe for each
encoder--factor pair on frozen panel embeddings using article-grouped five-fold
cross-validation. Feature standardization, regularization and evaluation are identical
across encoders; each encoder keeps its own documented input preprocessing. Full probe settings are given in Appendix~\ref{app:probing}.

We evaluate accessibility in two complementary settings. The \textbf{broad benchmark} uses
all 23 factors and measures how well factor-positive panels can be distinguished from the
broader literature corpus. The \textbf{explicit-polarity benchmark} uses the eight factors
with sufficient present and absent examples and measures direct present-versus-absent
discrimination. We use the broad benchmark primarily for encoder-level comparison and
explicit polarity for factor-level analysis.

Figure~\ref{fig:encoders} summarizes the broad 23-factor benchmark and its context-matched
controls. Table~\ref{tab:access} reports the full encoder comparison under both broad and
explicit-polarity evaluation.

\subsection{Foundation models differ in overall morphology accessibility}
\label{sec:setup}

\begin{figure}[tbp]
\centering
\revfig{\includegraphics[width=\revfigwidth]{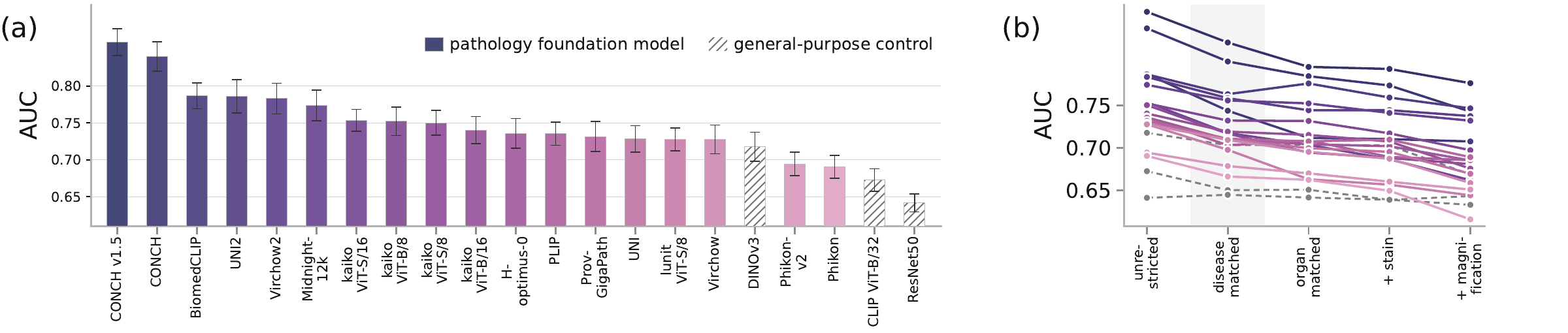}}
\caption{Guideline-factor accessibility: \textbf{(a)} unrestricted, \textbf{(b)} context-matched. \rev{Bars are s.e.m.\ over 23 factors.}}
\label{fig:encoders}
\end{figure}

Foundation models differ substantially in morphology accessibility from their frozen
features. On the broad 23-factor
benchmark, macro AUC ranges from $0.641$ for
ImageNet-pretrained ResNet-50 to $0.786$ for UNI2 \rev{among the vision-only encoders}
(Figure~\ref{fig:encoders}a). \rev{Among the vision--language encoders, CONCH v1.5 and CONCH
reach $0.860$ and $0.840$, BiomedCLIP $0.787$, PLIP $0.736$, and general-purpose CLIP
$0.673$.} The
strongest \rev{pathology} encoders remain ahead as comparison panels are matched
\rev{on disease, or progressively on organ, stain, and magnification}
(Figure~\ref{fig:encoders}b\rev{; Appendix~\ref{app:broadcontrols}}).
Under the strictest matching condition, the mean decrease is
$0.055$ AUC \rev{for the vision-only encoders}, while the relative encoder ordering remains
largely preserved.

The same encoder-level structure appears under explicit-polarity evaluation. UNI2 reaches
$0.702$ macro AUC across the eight eligible factors, followed by Virchow2 at $0.694$ and
Midnight-12k at $0.688$. The general-purpose DINOv3 encoder reaches $0.639$ and ResNet-50
$0.579$. \rev{Among the vision--language encoders, CONCH v1.5 and CONCH reach $0.776$ and
$0.737$, BiomedCLIP $0.646$, PLIP $0.642$, and general-purpose CLIP $0.582$.} Across the 16 \rev{vision-only} encoders, the ranking obtained from the broad 23-factor
benchmark correlates strongly with the explicit-polarity ranking (Spearman $\rho = 0.897$).

The differences are also visible within model families. UNI2 improves over UNI by $0.074$
polarity AUC and is higher on 6 of 8 factors; Virchow2 improves over Virchow by $0.084$ and
is higher on 7 of 8. UNI2 exceeds DINOv3 by $0.063$ and ResNet-50 by $0.123$.

\begin{table}[htbp]
\caption{Morphology accessibility across \rev{21} frozen encoders. Values are macro AUC over
factors; $\dagger$ marks the \rev{three} non-pathology encoders.}
\label{tab:access}
\centering
\scriptsize
\begin{tabular}{@{}llcccccc@{}}
\toprule
& & \multicolumn{5}{c}{\textbf{Broad, 23 factors}} & \textbf{Polarity} \\
\cmidrule(lr){3-7}\cmidrule(lr){8-8}
\rev{\textbf{Type}} & \textbf{Encoder} & Unrestr. & Disease & Organ & +Stain & +Mag. & 8 factors \\
\midrule
\rev{\multirow{16}{*}{\rotatebox[origin=c]{90}{\textit{Vision}}}} & UNI2 & .786 & .763 & .776 & .759 & .746 & .702 \\
& Virchow2 & .783 & .758 & .744 & .744 & .737 & .694 \\
& Midnight-12k & .774 & .756 & .752 & .741 & .732 & .688 \\
& kaiko ViT-S/16 & .754 & .717 & .704 & .687 & .662 & .661 \\
& kaiko ViT-B/8 & .752 & .732 & .732 & .717 & .697 & .664 \\
& kaiko ViT-S/8 & .750 & .717 & .694 & .688 & .681 & .639 \\
& kaiko ViT-B/16 & .740 & .719 & .715 & .707 & .676 & .630 \\
& H-optimus-0 & .736 & .710 & .704 & .702 & .685 & .643 \\
& Prov-GigaPath & .732 & .711 & .708 & .710 & .689 & .637 \\
& UNI & .729 & .710 & .700 & .695 & .670 & .628 \\
& Lunit ViT-S/8 & .728 & .698 & .663 & .657 & .644 & .643 \\
& Virchow & .728 & .709 & .695 & .687 & .659 & .610 \\
& DINOv3$^\dagger$ & .718 & .703 & .704 & .703 & .669 & .639 \\
& Phikon-v2 & .694 & .679 & .670 & .660 & .651 & .565 \\
& Phikon & .691 & .666 & .662 & .650 & .616 & .605 \\
& ResNet-50$^\dagger$ & .641 & .645 & .642 & .639 & .633 & .579 \\
\midrule
\rev{\multirow{5}{*}{\rotatebox[origin=c]{90}{\textit{VLM}}}} & \rev{CONCH v1.5} & \rev{.860} & \rev{.824} & \rev{.795} & \rev{.793} & \rev{.776} & \rev{.776} \\
& \rev{CONCH} & \rev{.840} & \rev{.801} & \rev{.784} & \rev{.773} & \rev{.743} & \rev{.737} \\
& \rev{BiomedCLIP} & \rev{.787} & \rev{.744} & \rev{.712} & \rev{.710} & \rev{.708} & \rev{.646} \\
& \rev{PLIP} & \rev{.736} & \rev{.703} & \rev{.709} & \rev{.689} & \rev{.686} & \rev{.642} \\
& \rev{CLIP ViT-B/32$^\dagger$} & \rev{.673} & \rev{.650} & \rev{.651} & \rev{.639} & \rev{.644} & \rev{.582} \\
\bottomrule
\end{tabular}
\end{table}

\subsection{Some morphology factors are consistently more accessible than others}

Section~\ref{sec:setup} compares encoders after averaging over morphology factors. We now
ask the complementary question: are some morphology factors consistently more accessible
than others across encoders? To isolate factor-level differences, we use the
explicit-polarity benchmark, which directly compares present and absent examples of the same
morphology.

Averaged across the 16 \rev{vision-only} encoders, accessibility ranges from $0.733$ AUC for mitotic activity
to $0.532$ for lymphovascular invasion (Table~\ref{tab:factorlevel}). Tumour necrosis and
cytologic atypia are also relatively accessible, at $0.686$ and $0.660$, whereas nuclear
pleomorphism, dysplasia, and vasculitis fall in the intermediate
$0.616$--$0.627$ range. \rev{The five vision--language encoders follow a similar ordering, from $0.756$ for
mitotic activity to $0.612$ for lymphovascular invasion.}

\begin{table}[htbp]
\caption{\rev{Explicit-polarity accessibility by morphology factor, split by encoder group.
Values are the mean within each group $\pm$ its standard error.}}
\label{tab:factorlevel}
\centering
\small
\setlength{\tabcolsep}{4pt}
\resizebox{\textwidth}{!}{%
\begin{tabular}{@{}lrrcccc@{}}
\toprule
& & & \multicolumn{2}{c}{\textbf{AUC}} & \multicolumn{2}{c}{\textbf{AP}} \\
\cmidrule(lr){4-5}\cmidrule(lr){6-7}
\textbf{Factor} & \textbf{Pres.} & \textbf{Abs.} & \rev{Vision-only (16)} & \rev{Vision--language (5)} & \rev{Vision-only (16)} & \rev{Vision--language (5)} \\
\midrule
Mitotic activity & 1{,}085 & 149 & $0.733 \pm 0.013$ & \rev{$0.756 \pm 0.043$} & $0.947 \pm 0.003$ & \rev{$0.949 \pm 0.011$} \\
Tumour necrosis & 594 & 60 & $0.686 \pm 0.013$ & \rev{$0.724 \pm 0.049$} & $0.949 \pm 0.003$ & \rev{$0.958 \pm 0.010$} \\
Cytologic atypia & 1{,}849 & 272 & $0.660 \pm 0.009$ & \rev{$0.692 \pm 0.050$} & $0.924 \pm 0.003$ & \rev{$0.928 \pm 0.015$} \\
Invasive component & 765 & 33 & $0.640 \pm 0.026$ & \rev{$0.697 \pm 0.015$} & $0.972 \pm 0.003$ & \rev{$0.979 \pm 0.002$} \\
Nuclear pleomorph. & 753 & 35 & $0.627 \pm 0.017$ & \rev{$0.674 \pm 0.059$} & $0.972 \pm 0.002$ & \rev{$0.974 \pm 0.006$} \\
Dysplasia & 316 & 45 & $0.620 \pm 0.020$ & \rev{$0.635 \pm 0.037$} & $0.907 \pm 0.008$ & \rev{$0.917 \pm 0.010$} \\
Vasculitis & 268 & 78 & $0.616 \pm 0.010$ & \rev{$0.622 \pm 0.040$} & $0.841 \pm 0.005$ & \rev{$0.844 \pm 0.025$} \\
Lymphovascular inv. & 185 & 31 & $0.532 \pm 0.012$ & \rev{$0.612 \pm 0.022$} & $0.869 \pm 0.005$ & \rev{$0.885 \pm 0.011$} \\
\bottomrule
\end{tabular}}
\end{table}

These differences indicate that factor accessibility varies substantially across morphology.
Mitotic activity is recoverable from most encoders, whereas lymphovascular invasion remains
difficult across nearly all of them.

Factor-level comparisons are sensitive to the evaluation setting: factor rankings differ
substantially between broad and explicit-polarity evaluation ($\rho = -0.357$).
We therefore use explicit polarity for all factor-level analyses.

\subsection{Encoders have morphology-specific representation profiles}

The results so far reveal two global effects: some encoders have higher morphology
accessibility overall, and some factors are more accessible across nearly all encoders. We next ask
whether these two effects fully explain the accessibility matrix, or whether individual
encoders have additional strengths and weaknesses for particular morphology factors.

Let $A_{m,f}$ denote the accessibility of factor $f$ for encoder $m$. We decompose the
matrix into an overall mean, an encoder effect, a factor effect, and an encoder--factor
interaction:
\[
A_{m,f} = \bar A + (\bar A_{m,\cdot}-\bar A) + (\bar A_{\cdot,f}-\bar A) + I_{m,f}.
\]
The interaction term $I_{m,f}$ measures the part that cannot be explained by an encoder
being globally stronger or a factor being globally easier. A large interaction therefore
indicates morphology-specific differences between encoder representations.

Under explicit polarity, factor identity explains $\mathbf{44.3\%}$ of the total variation
and encoder identity $\mathbf{20.2\%}$, while the encoder--factor interaction explains
$\mathbf{35.5\%}$ (Table~\ref{tab:decomp}). Thus, more than one third of accessibility
variation depends on the specific encoder--factor combination.

\begin{table}[H]
\caption{\rev{Variance decomposition of the accessibility matrix, within each encoder group.}}
\label{tab:decomp}
\centering
\small
\setlength{\tabcolsep}{5pt}
\begin{tabular}{@{}lcccccc@{}}
\toprule
& \multicolumn{3}{c}{\rev{\textbf{Vision-only (16)}}} & \multicolumn{3}{c}{\rev{\textbf{Vision--language (5)}}} \\
\cmidrule(lr){2-4}\cmidrule(lr){5-7}
\textbf{Evaluation} & Factor & Encoder & Inter. & \rev{Factor} & \rev{Encoder} & \rev{Inter.} \\
\midrule
Broad, 23 factors & 76.9\% & 14.5\% & 8.6\% & \rev{54.4\%} & \rev{40.6\%} & \rev{5.0\%} \\
Broad, same 8 factors & 76.9\% & 14.7\% & 8.4\% & \rev{54.3\%} & \rev{41.5\%} & \rev{4.2\%} \\
Explicit polarity, 8 factors & 44.3\% & 20.2\% & 35.5\% & \rev{24.4\%} & \rev{53.6\%} & \rev{22.1\%} \\
\bottomrule
\end{tabular}
\end{table}

UNI2 and Virchow2 have similar macro polarity AUC, $0.702$ and $0.694$, but differ in which
factors they make accessible: UNI2 is higher on invasive component ($0.785$ versus $0.651$),
Virchow2 on mitotic activity ($0.820$ versus $0.761$). Their aggregate scores conceal
opposing factor-level differences.
Likewise, UNI2 has a clear aggregate advantage over DINOv3 and UNI, but exceeds DINOv3 on
only five of eight factors and UNI on six of eight.

Aggregate accessibility therefore does not capture the factor-level differences between
encoders: they differ not only in overall morphology accessibility, but in which specific
factors are most accessible. In Section~\ref{sec:select} we
ask whether these accessibility differences translate into differences in downstream
sensitivity.

\FloatBarrier
\section{What morphology information is a downstream model sensitive to?}
\label{sec:select}

Section~\ref{sec:probe} showed that foundation models differ in their factor-accessibility
profiles. We now ask whether those differences affect what a downstream predictor
is sensitive to. We study this \rev{in nine prediction settings with all 21 encoders}: for
each encoder \rev{and setting} we train the same downstream model, and then selectively remove the
representation component associated with one morphology factor at a time. If removing a
factor changes downstream performance, we call the predictor \textbf{sensitive} to that
factor, and we quantify \textbf{factor sensitivity} by the signed AUC drop
$\mathrm{AUC}_{\mathrm{original}} - \mathrm{AUC}_{\mathrm{erased}}$.

We run these interventions for the eight factors with enough explicitly present and
explicitly absent examples to fit a polarity direction, removing that direction
\citep{belrose2023leace} from every patch representation and rerunning the trained
classifier without retraining either the encoder or the downstream model. The melanoma
analyses use $1{,}741$ VisioMel slides \citep{visiomel2025} with
relapse, ulceration and Breslow thickness (\rev{$\geq 2$mm}) as endpoints. \rev{The colorectal
analyses use TCGA-COAD, TCGA-READ and their pooled cohort, each with lymphatic invasion and
nodal status as endpoints, giving nine settings in total
(Appendix~\ref{app:cohort}).} The downstream model is a common
ABMIL architecture \citep{ilse2018abmil} on fixed data splits,
and matched random-direction removal serves as a control. Training and intervention
settings are given in Appendix~\ref{app:intervention}. Figure ~\ref{fig:panels} gives a retrieval-based view of the factors on two melanoma slides.

\begin{figure}[tbp]
\centering
\includegraphics[width=\textwidth]{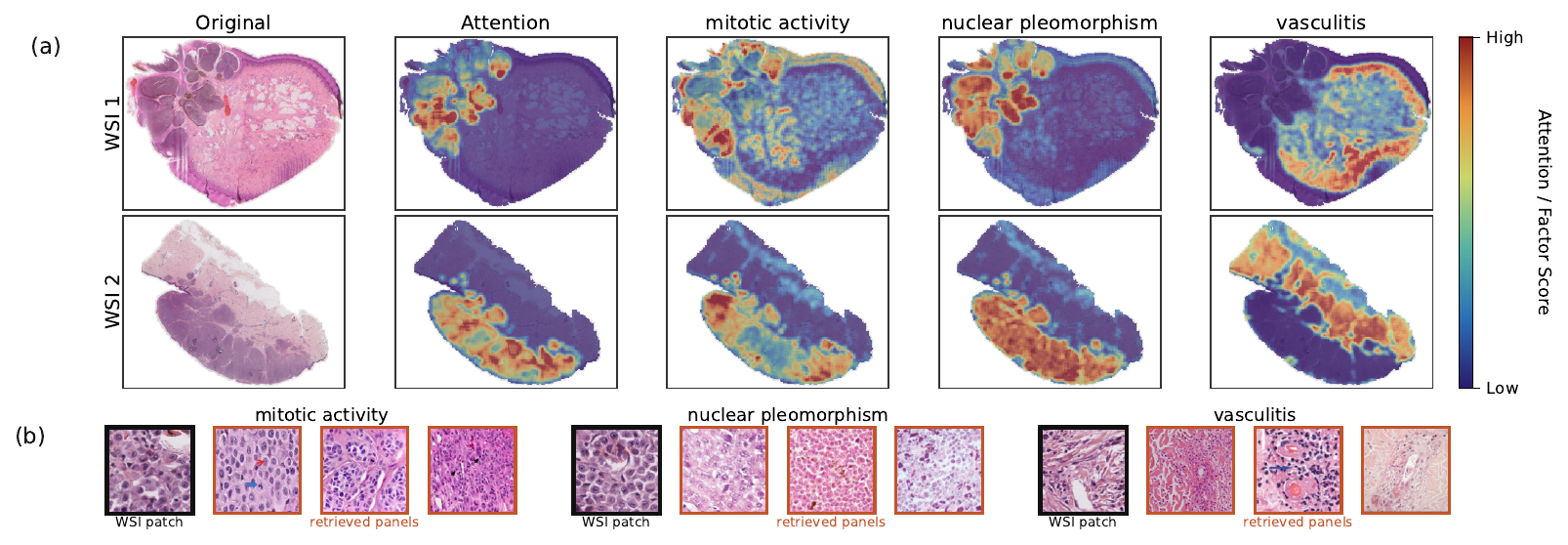}
\caption{A relapse model's attention and retrieval-based factor scores on two melanoma
slides.}
\label{fig:panels}
\end{figure}

Targeted erasure reduces mean polarity-probe AUC from $0.639$ to $0.482$, while
matched random-direction removal leaves it at $0.637$ \rev{($0.676$, $0.526$ and $0.672$ for
the vision--language encoders). A nonlinear probe recovers part of the erased signal
(Appendix~\ref{app:nonlinear}).} Downstream
no-op and random perturbations have negligible effects; full validation is given in
Appendix~\ref{app:controls}.

\subsection{Factor accessibility does not imply downstream sensitivity}
\label{sec:recover_effect}

Factor accessibility is weakly related to downstream sensitivity in relapse prediction
(Table~\ref{tab:factor_downstream}). Tumour necrosis is among the more accessible factors
(mean polarity AUC $0.686$), yet removing its associated information changes relapse AUC by
$0.16$ percentage points. Lymphovascular invasion shows the opposite pattern: it has the weakest
polarity accessibility among the eight factors ($0.532$), but its removal changes relapse
AUC by $0.43$ percentage points on average.

Across individual encoder--factor combinations, the pooled rank correlation between
accessibility and relapse sensitivity is $\rho = 0.114$ \rev{for the 16 vision-only encoders and $\rho = 0.335$ for the five
vision--language encoders}. Because factors differ in their overall accessibility, we also compute
the correlation separately within each factor, comparing encoders only against other
encoders evaluated on the same morphology. The median within-factor correlation is
$-0.003$, with six of eight factors between $-0.132$ and $+0.285$. A factor can be highly
accessible on the literature benchmark yet have little downstream sensitivity, while
comparatively weak accessibility can still correspond to a measurable downstream effect. \rev{The relation remains weak across all nine settings
(Table~\ref{tab:accsens}).}

\begin{table}[htbp]
\caption{Factor accessibility and relapse sensitivity by encoder group.
Polarity AUC and the seed-averaged signed AUC decrease (percentage points) are
mean $\pm$ standard error across encoders within each group. \emph{Above random}
and \emph{top factor} are defined in Appendix~\ref{app:controls}.}
\label{tab:factor_downstream}
\centering
\scriptsize
\setlength{\tabcolsep}{4pt}
\begin{tabular}{@{}lcccccccc@{}}
\toprule
& \multicolumn{4}{c}{\textbf{Vision-only (16 encoders)}} & \multicolumn{4}{c}{\rev{\textbf{Vision--language (5 encoders)}}} \\
\cmidrule(lr){2-5}\cmidrule(lr){6-9}
\textbf{Factor} & \shortstack{\textbf{Polarity}\\\textbf{AUC}} & \shortstack{\textbf{Downstream}\\\textbf{effect (pp)}} & \shortstack{\textbf{Above}\\\textbf{random}} & \shortstack{\textbf{Top}\\\textbf{factor}} & \rev{\shortstack{\textbf{Polarity}\\\textbf{AUC}}} & \rev{\shortstack{\textbf{Downstream}\\\textbf{effect (pp)}}} & \rev{\shortstack{\textbf{Above}\\\textbf{random}}} & \rev{\shortstack{\textbf{Top}\\\textbf{factor}}} \\
\midrule
Mitotic activity & $0.733 \pm 0.013$ & 0.85\,\rev{$\pm$ 0.20} & 15/16 & 2/16 & \rev{$0.756 \pm 0.043$} & \rev{1.19 $\pm$ 0.42} & \rev{5/5} & \rev{3/5} \\
Cytologic atypia & $0.660 \pm 0.009$ & 0.57\,\rev{$\pm$ 0.13} & 15/16 & 5/16 & \rev{$0.692 \pm 0.050$} & \rev{0.69 $\pm$ 0.23} & \rev{5/5} & \rev{0/5} \\
Nuclear pleomorph. & $0.627 \pm 0.017$ & 0.46\,\rev{$\pm$ 0.20} & 10/16 & 3/16 & \rev{$0.674 \pm 0.059$} & \rev{0.18 $\pm$ 0.14} & \rev{2/5} & \rev{1/5} \\
Lymphovasc. invasion & $0.532 \pm 0.012$ & 0.43\,\rev{$\pm$ 0.12} & 13/16 & 3/16 & \rev{$0.612 \pm 0.022$} & \rev{0.44 $\pm$ 0.32} & \rev{2/5} & \rev{0/5} \\
Invasive component & $0.640 \pm 0.026$ & 0.26\,\rev{$\pm$ 0.09} & 10/16 & 1/16 & \rev{$0.697 \pm 0.015$} & \rev{0.21 $\pm$ 0.17} & \rev{2/5} & \rev{0/5} \\
Vasculitis & $0.616 \pm 0.010$ & 0.22\,\rev{$\pm$ 0.07} & 9/16 & 0/16 & \rev{$0.622 \pm 0.040$} & \rev{0.45 $\pm$ 0.43} & \rev{1/5} & \rev{1/5} \\
Tumour necrosis & $0.686 \pm 0.013$ & 0.16\,\rev{$\pm$ 0.09} & 6/16 & 2/16 & \rev{$0.724 \pm 0.049$} & \rev{0.25 $\pm$ 0.10} & \rev{3/5} & \rev{0/5} \\
Dysplasia & $0.620 \pm 0.020$ & 0.09\,\rev{$\pm$ 0.07} & 5/16 & 0/16 & \rev{$0.635 \pm 0.037$} & \rev{0.17 $\pm$ 0.06} & \rev{2/5} & \rev{0/5} \\
\bottomrule
\end{tabular}
\end{table}

\begin{table}[htbp]
\begin{revblock}
\caption{Rank correlation between factor accessibility and factor sensitivity in each
setting, over the 128 vision-only and 40 vision--language encoder--factor pairs.}
\label{tab:accsens}
\centering
\small
\setlength{\tabcolsep}{4pt}
\begin{tabular}{@{}lccccccccc@{}}
\toprule
& \multicolumn{3}{c}{\textbf{VisioMel}} & \multicolumn{2}{c}{\textbf{COAD}} & \multicolumn{2}{c}{\textbf{READ}} & \multicolumn{2}{c}{\textbf{Pooled}} \\
\cmidrule(lr){2-4}\cmidrule(lr){5-6}\cmidrule(lr){7-8}\cmidrule(lr){9-10}
\textbf{Group} & Relapse & Ulcer. & Breslow & LVI & Nodal & LVI & Nodal & LVI & Nodal \\
\midrule
Vision-only & $+0.114$ & $+0.075$ & $+0.040$ & $-0.135$ & $+0.169$ & $+0.105$ & $-0.031$ & $+0.110$ & $+0.044$ \\
Vision--language & $+0.335$ & $+0.354$ & $+0.219$ & $+0.163$ & $+0.071$ & $+0.049$ & $+0.320$ & $+0.203$ & $+0.109$ \\
\bottomrule
\end{tabular}\par
\end{revblock}
\end{table}

\begin{revblock}
\subsection{Factor sensitivity is specific to the encoder--task pair}
\label{sec:encoders}

Factor sensitivity characterizes an encoder used for a particular task.
To examine these two sources of variation, we compare the eight-factor
sensitivity profiles across training runs, encoders, and tasks.

With the encoder and task fixed, the profiles are reproducible across
training runs. For relapse prediction, their mean Spearman correlation
is $\rho = 0.861 \pm 0.013$ among vision-only encoders. Profiles from
different encoders are much less similar ($\rho = 0.186 \pm 0.018$).
Vision--language encoders show the same pattern, with correlations of
$0.854 \pm 0.031$ across training runs and $0.258 \pm 0.050$ across
encoders. Thus, encoder choice changes the relative sensitivity to the
eight interventions beyond the variation observed from retraining.

Sensitivity also depends on the task learned from a representation.
Holding the encoder and factor-removal directions fixed, we compare
relapse, ulceration, and Breslow-thickness prediction. Among vision-only
encoders, profiles are more similar across training runs within a task
($\rho = 0.865$) than across tasks ($\rho = 0.459$).
The same representation therefore supports different sensitivity profiles
depending on the prediction task. Appendix~\ref{app:extsens} gives the full
analysis; Appendix~\ref{app:intervention} reports additional experiments
on colorectal prediction, patch deletion, and literature resampling.
\end{revblock}

\begin{figure}[tbp]
\centering
\vthfig{\includegraphics[width=\revfigwidth]{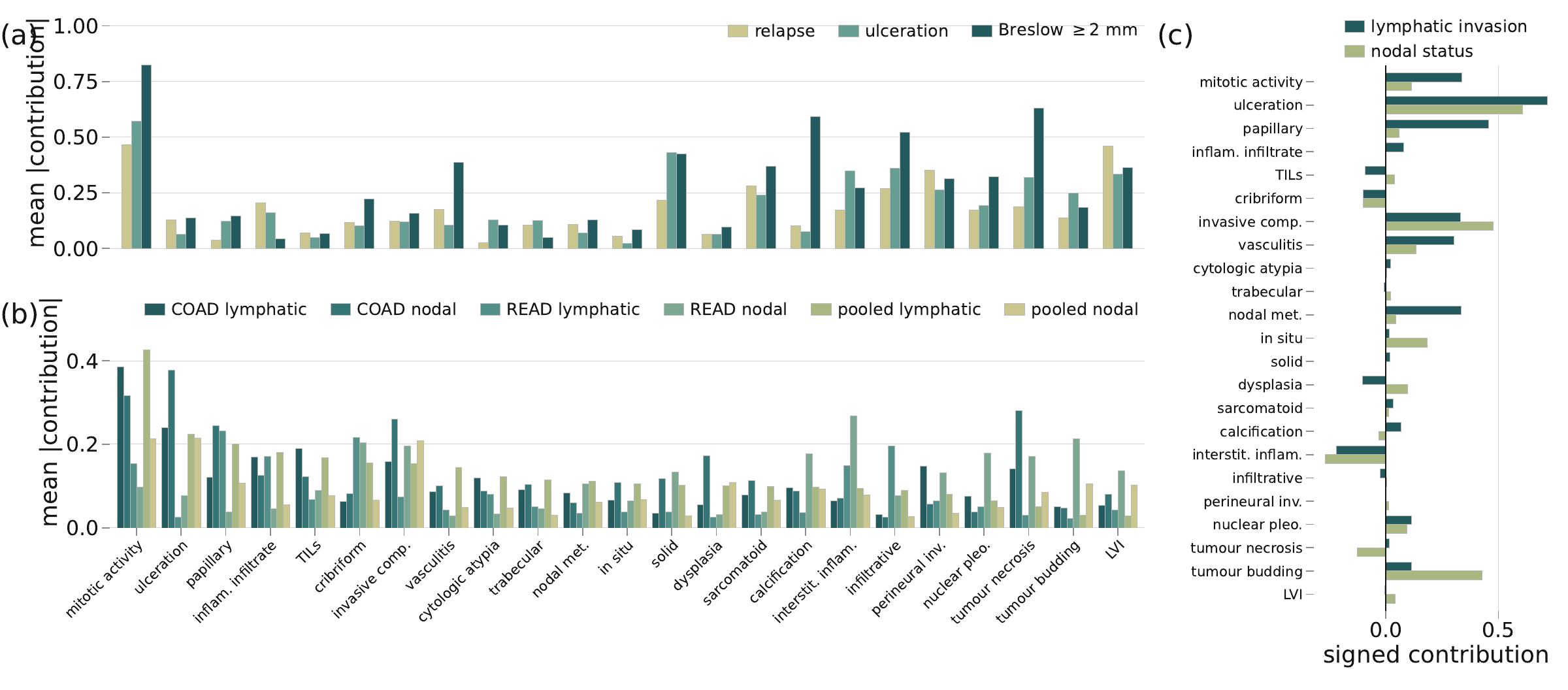}}
\caption{\rev{UNI2 factor contributions in the bottleneck: VisioMel (a), colorectal (b), one case (c).}}
\label{fig:fcb}
\end{figure}

\begin{revblock}
\section{A factor concept bottleneck}
\label{sec:fcb}

Section~\ref{sec:select} measures how a trained predictor responds to
removing factor-associated information. We now make the role of the factor
scores explicit in the prediction itself. Our \emph{factor concept
bottleneck} (FCB) uses only the 23 factor scores, so that each prediction
logit decomposes into named factor contributions.

For each encoder, we fit one logistic-regression scorer per factor on
the literature panels and apply the scorers to every patch. A
gated-attention module pools these patch-level scores into 23 slide-level
scores. A linear prediction head then assigns a weight to each pooled
score. The resulting logit is a bias plus the sum of the weighted scores,
allowing us to inspect how each factor score contributes to a prediction
(Appendix~\ref{app:scorers}).

This decomposition supports inspection of individual predictions and
comparison across endpoints. Figure~\ref{fig:fcb} illustrates both uses
for UNI2: the population summaries show which factor scores contribute
most to each endpoint, while the individual-case example shows the
scores that support or oppose each prediction. The factors with the
largest contributions differ across endpoints, making the task-specific
use of the shared factor vocabulary visible.

We evaluate the predictive performance of this restricted model in the
same nine settings as Section~\ref{sec:select}, comparing FCB with
embedding-based ABMIL on identical held-out cases.
Averaged over the 21 encoders, FCB is \vth{$0.021$--$0.072$} AUC below ABMIL
(Table~\ref{tab:fcbperf}). Higher factor accessibility is associated with
higher FCB AUC: the median Spearman correlation across encoders is
$\rho = \vth{+0.572}$ over the nine settings
(Appendix~\ref{app:accfcb}).
\end{revblock}

\begin{table}[htbp]
\begin{revblock}
\caption{Factor concept bottleneck against embedding-based ABMIL on identical held-out
cases, averaged within each encoder group and over all 21 encoders.}
\label{tab:fcbperf}
\centering
\scriptsize
\setlength{\tabcolsep}{3.5pt}
\begin{tabular}{@{}lr ccc ccc ccc@{}}
\toprule
& & \multicolumn{3}{c}{\textbf{Vision-only}} & \multicolumn{3}{c}{\textbf{Vision--language}} & \multicolumn{3}{c}{\textbf{All 21}} \\
\cmidrule(lr){3-5}\cmidrule(lr){6-8}\cmidrule(lr){9-11}
\textbf{Setting} & \textbf{Cases} & ABMIL & FCB & $\Delta$ & ABMIL & FCB & $\Delta$ & ABMIL & FCB & $\Delta$ \\
\midrule
VisioMel relapse & 1{,}741 & 0.789 & \vth{0.756} & \vth{$-0.033$} & 0.795 & \vth{0.787} & \vth{$-0.008$} & \vth{0.790} & \vth{0.763} & \vth{$-0.027$} \\
VisioMel ulceration & 1{,}741 & \vth{0.916} & \vth{0.829} & \vth{$-0.087$} & \vth{0.902} & \vth{0.879} & \vth{$-0.023$} & \vth{0.913} & \vth{0.841} & \vth{$-0.072$} \\
VisioMel Breslow $\geq 2$mm & 1{,}741 & \vth{0.925} & \vth{0.870} & \vth{$-0.054$} & \vth{0.922} & \vth{0.914} & \vth{$-0.009$} & \vth{0.924} & 0.881 & \vth{$-0.043$} \\
COAD lymphatic invasion & 405 & \vth{0.668} & \vth{0.619} & \vth{$-0.049$} & \vth{0.654} & \vth{0.650} & \vth{$-0.004$} & \vth{0.665} & \vth{0.627} & \vth{$-0.038$} \\
COAD nodal status & 405 & \vth{0.654} & \vth{0.581} & \vth{$-0.072$} & \vth{0.612} & \vth{0.605} & \vth{$-0.007$} & \vth{0.644} & \vth{0.587} & \vth{$-0.057$} \\
READ lymphatic invasion & 141 & \vth{0.663} & \vth{0.616} & \vth{$-0.047$} & \vth{0.620} & \vth{0.660} & \vth{$+0.040$} & \vth{0.652} & \vth{0.626} & \vth{$-0.026$} \\
READ nodal status & 141 & \vth{0.631} & \vth{0.598} & \vth{$-0.033$} & \vth{0.629} & \vth{0.647} & \vth{$+0.017$} & \vth{0.631} & \vth{0.610} & \vth{$-0.021$} \\
Pooled lymphatic invasion & 546 & \vth{0.691} & \vth{0.650} & \vth{$-0.041$} & \vth{0.671} & \vth{0.661} & \vth{$-0.010$} & \vth{0.687} & \vth{0.653} & \vth{$-0.034$} \\
Pooled nodal status & 546 & 0.642 & \vth{0.581} & \vth{$-0.061$} & \vth{0.633} & \vth{0.615} & \vth{$-0.019$} & \vth{0.640} & \vth{0.589} & \vth{$-0.051$} \\
\bottomrule
\end{tabular}\par
\end{revblock}
\end{table}

\section{Discussion and conclusion}

The benchmark labels are grounded in caption assertions rather than
independent image-level pathologist annotation. \rev{The automated and human
audits assess fidelity to the published source, but do not establish
visual validity. Factor-level AUCs also reflect supervision quality
and example composition. Caption-derived supervision may favour
vision--language encoders, whose pretraining data may also overlap with
the benchmark.}

\rev{Factor removal measures sensitivity to the targeted linear score
and correlated information removed with it, rather than the isolated
effect of the named morphology.}
The factor direction is learned from literature panels, while the
erasure operator is estimated from downstream training-fold patches.
Finally, the downstream experiments use two cancer types and five
prediction targets, so \rev{generalization beyond these settings
remains untested}.

\rev{Within this scope, the benchmark reveals differences between
encoders and downstream predictors that aggregate accuracy does not
capture.} Foundation models differ not only in overall morphology
accessibility, but also in which specific factors are most accessible,
so models with nearly identical aggregate scores can make different
morphological information available.

Representation content and downstream sensitivity are also distinct.
\rev{Across nine melanoma and colorectal settings, factor} accessibility
is only weakly related to factor sensitivity: morphology that is easy
to recover is not necessarily morphology a predictor is sensitive to.
Sensitivity also changes when either the encoder or the downstream task
changes, while remaining reproducible across independent retraining.
\rev{Sensitivity therefore describes the encoder--task pair. Measuring
it separately lets us examine how a trained predictor responds to
factor-associated information, which cannot be inferred from
accessibility alone.}

The methodological contribution is a model-independent semantic framework
for foundation-model interpretation. The morphology factors are defined
externally from pathology reporting standards, before analysing any
encoder, and are then mapped separately into each representation.
\rev{This lets us compare heterogeneous encoders on the same morphology
findings. The same factors also support a concept bottleneck whose
prediction logits decompose into named factor contributions, allowing
individual predictions to be inspected and contributions to be compared
across tasks. Encoders with higher accessibility achieve better
bottleneck performance, an association that persists after
controlling for encoder type (Appendix~\ref{app:accfcb}). The benchmark thus helps assess
which encoders support prediction using these morphology scores.}

\clearpage

\subsection*{AI use statement}

Generative AI tools were used to assist with code generation, ontology extraction and
factor-specific terminology drafting, assertion-polarity labelling as an explicit
component of the method, brainstorming and feedback on experimental design and analysis,
interpretation and presentation of results, and drafting and editing text. Ontology
extraction from guideline PDFs was followed by page-by-page human verification.
AI-assisted methodological suggestions and interpretations were reviewed by the authors
against the underlying experiments, and AI-generated code used in the reported analyses
was reviewed and validated through reproducible loading, alignment, and permutation
tests.

\subsection*{Ethics statement}

The corpus derives from open-access literature. Article licences are resolved
individually; panels under NoDerivatives or bespoke terms will be released as source
coordinates rather than crops, and the same rule governs what the paper reproduces: every
literature panel shown in Figure~\ref{fig:pipeline} is CC0, and every panel shown in
Figure~\ref{fig:panels} is CC~BY, reproduced as a crop with attribution to its source article ---
\rev{PMC7529790, PMC11649512 and PMC8656048}
(mitotic activity); \rev{PMC6885028, PMC10948534 and
PMC10813857} (nuclear pleomorphism); \rev{PMC5500070,
PMC9751513 and PMC8195763} (vasculitis).
\rev{The panels in Figures~\ref{fig:polarityexamples} and~\ref{fig:pipelineexamples} are
reproduced under the applicable licences and originate from PMC10852329, PMC11284181,
PMC12552390, PMC12602128, PMC1513243, PMC3662161, PMC4462112, PMC5521932, PMC5719122,
PMC6730897, PMC7371671, PMC7969289, PMC10111795, PMC12161714, PMC9324200,
PMC12602374 and PMC9314252.}
Whole-slide data are public and de-identified, released by the French Society of Pathology
under CC BY 3.0 and Licence Ouverte 2.0 \citep{visiomel2025}. \rev{The colorectal
whole-slide data are from The Cancer Genome Atlas (TCGA-COAD and TCGA-READ) and are public
and de-identified.} The dataset is a research instrument for representation analysis and is neither intended
nor validated for clinical use.

\subsection*{Reproducibility statement}

The dataset is at \url{https://huggingface.co/datasets/xinhez/PaCE} and the code at
\url{https://github.com/xinhez/pace}. The dataset provides the panel images, their
captions, the factor labels with polarity, and frozen panel features for all
\rev{21} encoders. The code provides the construction pipeline, the accessibility
probes, the erasure intervention, and the factor concept bottleneck, together with the
factor terminology and the matching rules.

\bibliography{iclr2027_conference}
\bibliographystyle{iclr2027_conference}

\clearpage
\appendix

\section{Benchmark construction and validation}
\label{app:data}

\subsection{Morphology factors and search terms}
\label{app:vocab}

We extract reporting elements from current ICCR and RCPath cancer-reporting documents
and normalize them to histologically assessable morphology factors: synonymous entries are
merged, and administrative, non-histologic and non-visual elements are excluded. Removed
entries include ISBNs, section headings, form prompts, and permissible values parsed as
element names.

We exclude two terminology classes that produce systematically incorrect retrievals:
anatomical layer names, which primarily retrieve normal structure, and entity names, which
are often dominated by non-diagnostic experimental contexts. Exclusion decisions and their
corresponding rules are retained as benchmark metadata.

Factor-specific search terms combine LLM-assisted term drafting, a manually curated
caption-idiom lexicon, and corpus-derived terms. Retrieved captions are then manually
reviewed to remove ambiguous or systematically incorrect matches. After normalization and review, 35 factors carry a reviewed term list and are taken forward
for literature retrieval.

\subsection{Literature retrieval and panel--caption extraction}
\label{app:matching}

Candidate figures are retrieved from the PubMed Central Open Access corpus by matching the
factor-specific lexicon against locally extracted figure captions, and are restricted to
histopathology content before panel-level processing. Compound figures are split with the
MedPMC multi-panel figure separation model \citep{kim2026medpmc}, a YOLOv10 detector
\citep{wang2024yolov10} fine-tuned for subfigure detection, and panel-specific captions are
produced with the MedPMC caption-separation model, a fine-tune of InternVL2.5-4B-MPO
\citep{chen2024expanding,wang2024mpo}. Each detected panel is paired with its
panel-specific subcaption.

\subsection{Factor matching, assertion labelling and benchmark filtering}
\label{app:inventory}

Factor matching is lexical and polarity-blind: a caption is retrieved whenever it matches
the factor lexicon, regardless of whether the finding is asserted or negated. We classify
reporting-element--panel pairs as \emph{present}, \emph{absent}, \emph{uncertain} or
\emph{not about the panel} using Qwen3.6-27B-FP8 \citep{qwen2026qwen36}, with fixed
few-shot examples and greedy decoding. For the 22 broad reporting elements carried forward
from guideline extraction, we apply five-sample self-consistency to $16{,}040$ candidate
pairs and retain only unanimous present or absent assignments.

We then remove pairs supported only by withdrawn search terms or lacking panel bounding
boxes, and merge duplicates. The matched lexicon terms map each retained pair to one or more
of the finer morphology factors of Table~\ref{tab:vocab}, producing a separate
factor--panel example for each; a pair retrieved through a broad element can therefore yield
more than one example. This mapping assigns labels rather than localizing regions within
panels. Examples outside the released panel corpus are excluded.

Of the 35 candidate factors, we exclude histologic type, histologic grade and tumour extent
of invasion as higher-order reporting tasks, and require at least 100 present examples of
each remaining factor; nine fall below that threshold. The resulting benchmark contains
$9{,}672$ factor--panel examples across 23 factors (Table~\ref{tab:vocab}). Eight factors
additionally meet the explicit-polarity criterion of at least 30 explicitly absent examples;
the eligible set is unchanged for thresholds from 20 to 31.

\begin{figure}[tb]
\centering
\revfig{\includegraphics[width=\revfigwidth]{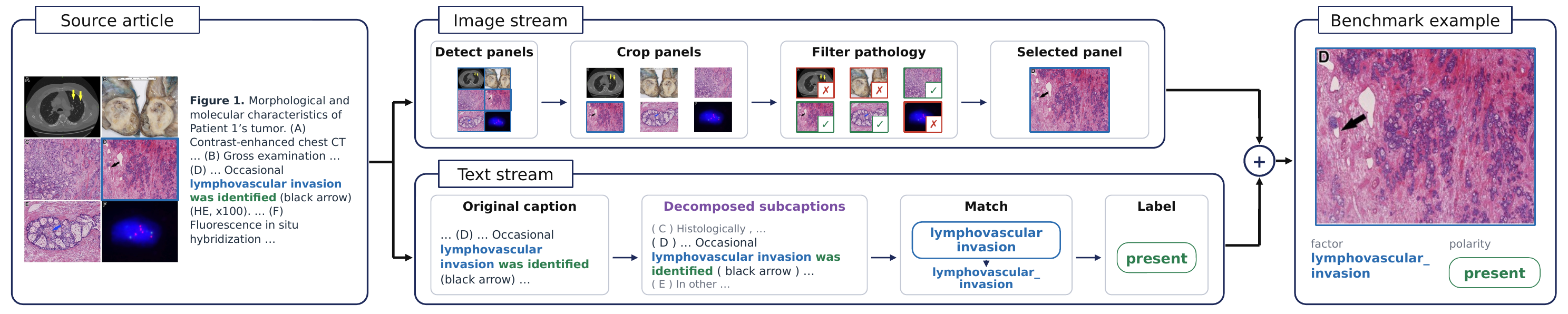}}\\[1.2ex]
\revfig{\includegraphics[width=\revfigwidth]{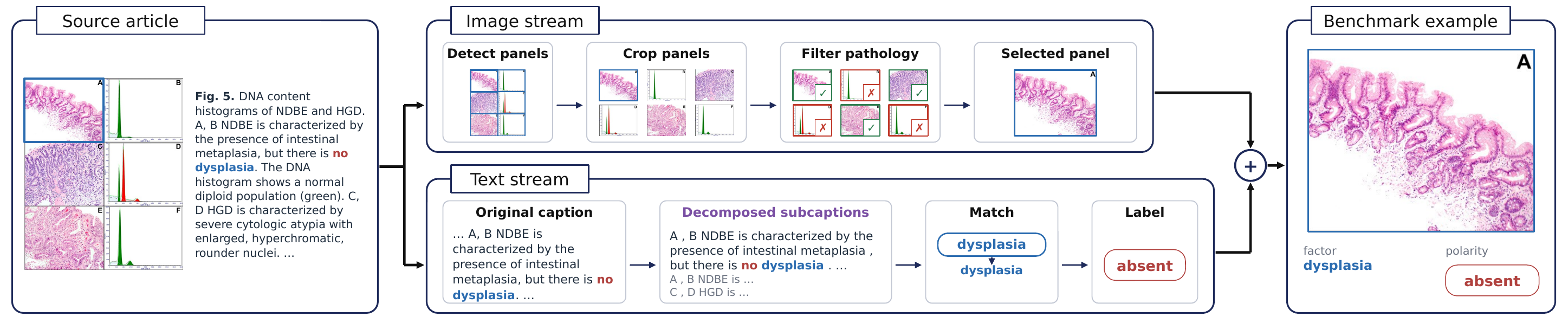}}
\caption{\rev{Labelling one panel: a present assertion (top) and an absent one (bottom).}}
\label{fig:pipelineexamples}
\end{figure}

\subsection{Independent label audit}
\label{app:validation}

We independently audit the retained labels using Gemma-4-31B-it \citep{gemma2026gemma4}, a
different model family from the Qwen model used for dataset construction, given the pipeline's prompt and exemplars
verbatim and shown only the factor, the matched terms and the subcaption. The sample of
1{,}000 factor--caption pairs, 800 present and 200 absent, was fixed by file hash before
labelling. Caption--label agreement is $99.3\%$ for present assertions and $97.0\%$ for absent
assertions, corresponding to $99.1\%$ after reweighting to the benchmark composition. Of the twelve
disagreements, ten arise from ambiguous captions and two from labelling errors.
Table~\ref{tab:audit} summarises the validation.

\begin{table}[htbp]
\caption{Label agreement and internal consistency checks.}
\label{tab:audit}
\centering
\small
\begin{tabular}{@{}lrr@{}}
\toprule
\textbf{Validation} & \textbf{N} & \textbf{Agreement} \\
\midrule
Independent audit, present assertions & 800 & 99.3\% \\
Independent audit, absent assertions & 200 & 97.0\% \\
Independent audit, reweighted to the dataset & 1{,}000 & 99.1\% \\
Same-model relabelling & 300 & 98.7\% \\
Greedy versus five-sample majority & 16{,}040 & 97.0\% \\
\bottomrule
\end{tabular}
\end{table}

Table~\ref{tab:audit} also reports two internal consistency checks.
\emph{Same-model relabelling} re-labels 300 retained pairs with the same model family under
greedy decoding and recovers the shipped label in $98.7\%$ of cases; all four disagreements
are the greedy pass assigning \emph{not about the panel} where the shipped label is present
or absent. \emph{Greedy versus five-sample majority} compares the single-sample greedy label
with the five-sample self-consistency label over all $16{,}040$ pairs that received both,
agreeing on $97.0\%$.

The audit measures caption--label agreement; visual verification of the corresponding
morphology is outside the scope of this audit.

\begin{revblock}
\subsection{Human audit}
\label{app:humanaudit}

A human auditor reviewed 500 examples for each of eight questions covering six stages
of the pipeline (Table~\ref{tab:humanaudit}). Blind reviews, in which the pipeline's decision
was withheld, were completed before the visible-decision reviews.
\end{revblock}

\begin{table}[htbp]
\begin{revblock}
\caption{Human audit of the pipeline: $4{,}000$ judgments over eight questions, agreement
as mean $\pm$ s.d.\ across batches. \emph{(blind)} = pipeline decision withheld.}
\label{tab:humanaudit}
\centering
\scriptsize
\begin{tabular}{@{}lllc@{}}
\toprule
\textbf{Stream} & \textbf{Pipeline stage} & \textbf{What is judged} & \textbf{Agreement} \\
\midrule
Image & Panel gate & panel is histopathology & $0.998 \pm 0.004$ \\
      & Panel gate (blind) & panel is histopathology & $0.984 \pm 0.016$ \\
      & Panel cropping & crop isolates this panel & $0.952 \pm 0.024$ \\
\midrule
Text & Factor matching & factor follows from the span & $\mathbf{1.000 \pm 0.000}$ \\
     & Polarity & span asserts or denies the factor & $\mathbf{1.000 \pm 0.000}$ \\
     & Polarity (blind) & span asserts or denies the factor & $0.972 \pm 0.038$ \\
     & Caption decomposition & caption is split into panel spans & $0.950 \pm 0.020$ \\
\midrule
Matching & Panel--caption binding & span carries this panel's label & $0.970 \pm 0.013$ \\
\bottomrule
\end{tabular}\par
\end{revblock}
\end{table}

\section{Additional factor-accessibility results}
\label{app:probing}

\subsection{Experimental setup}
\label{app:probespec_s}

For each encoder--factor pair, logistic regression ($C = 1$) is fit on frozen panel
embeddings with five-fold cross-validation grouped by article. Features are standardized
using training-fold statistics. Broad accessibility uses caption-asserted present panels
against the remaining literature panels; explicit polarity uses explicitly present and
absent panels with class balancing within each training fold. Each encoder uses its
documented normalization, resolution and pooling rule.

\subsection{Robustness to context matching}
\label{app:broadcontrols}

\begin{revblock}

Context matching uses article-level MeSH organ-system annotations, image-derived
stain categories and figure-caption magnification as proxies for panel context.

\rev{Organ is taken from the MeSH disease-system headings of the panel's article,
stain from the panel image, and magnification from the figure caption. Organ resolves for
$8{,}774$ of the $11{,}564$ source panels and magnification for $7{,}331$; a panel enters a
matching level only if its key is complete at that level. At each nested level (organ;
organ and stain; organ, stain and magnification), a factor is evaluated on its positives and
one negative per positive with an identical key, and the unmatched baseline is recomputed on
the same retained factors. The disease-matched arm is separate from this sequence: a
factor's negatives are drawn from the MeSH disease groups that its positives occupy, up to
four per positive.}
\end{revblock}

Table~\ref{tab:access} reports per-encoder accessibility under each matching condition.
Under the strictest \rev{nested} condition, mean accessibility decreases by $0.055$ AUC
\rev{for the vision-only encoders} relative to the unrestricted setting.

\subsection{Full explicit-polarity accessibility}
\label{app:polarityfull}

Table~\ref{tab:polarity_full} reports the full encoder-by-factor accessibility matrix for
the eight factors with sufficient explicitly absent examples.

\begin{table}[htbp]
\caption{Explicit-polarity factor accessibility, every encoder and factor.}
\label{tab:polarity_full}
\centering
\scriptsize
\setlength{\tabcolsep}{4pt}
\begin{tabular}{@{}llccccccccc@{}}
\toprule
\rev{\textbf{Type}} & \textbf{Encoder} & Cyt. & Dysp. & Inv. & LVI & Mit. & Pleo. & Necr. & Vasc. & \textbf{Macro} \\
\midrule
\rev{\multirow{16}{*}{\rotatebox[origin=c]{90}{\textit{Vision}}}} & UNI2 & .721 & .712 & .785 & .485 & .761 & .720 & .801 & .633 & \textbf{.702} \\
 & Virchow2 & .737 & .728 & .651 & .482 & .820 & .708 & .736 & .690 & \textbf{.694} \\
 & Midnight-12k & .701 & .749 & .666 & .537 & .777 & .670 & .744 & .660 & \textbf{.688} \\
 & kaiko ViT-B/8 & .676 & .635 & .727 & .571 & .740 & .741 & .625 & .599 & \textbf{.664} \\
 & kaiko ViT-S/16 & .683 & .672 & .679 & .607 & .722 & .667 & .678 & .579 & \textbf{.661} \\
 & H-optimus-0 & .670 & .605 & .690 & .546 & .733 & .642 & .643 & .615 & \textbf{.643} \\
 & Lunit ViT-S/8 & .642 & .535 & .751 & .548 & .757 & .627 & .658 & .628 & \textbf{.643} \\
 & kaiko ViT-S/8 & .661 & .562 & .636 & .566 & .756 & .694 & .647 & .589 & \textbf{.639} \\
 & DINOv3$^\dagger$ & .619 & .519 & .750 & .570 & .785 & .553 & .652 & .662 & \textbf{.639} \\
 & Prov-GigaPath & .652 & .720 & .567 & .548 & .733 & .570 & .710 & .596 & \textbf{.637} \\
 & kaiko ViT-B/16 & .665 & .658 & .622 & .437 & .750 & .591 & .731 & .587 & \textbf{.630} \\
 & UNI & .629 & .567 & .687 & .497 & .706 & .594 & .679 & .664 & \textbf{.628} \\
 & Virchow & .647 & .563 & .626 & .526 & .688 & .508 & .713 & .607 & \textbf{.610} \\
 & Phikon & .596 & .649 & .485 & .560 & .717 & .565 & .705 & .562 & \textbf{.605} \\
 & ResNet-50$^\dagger$ & .614 & .524 & .449 & .586 & .606 & .590 & .634 & .632 & \textbf{.579} \\
 & Phikon-v2 & .648 & .524 & .467 & .441 & .672 & .600 & .613 & .559 & \textbf{.565} \\
\midrule
\rev{\multirow{5}{*}{\rotatebox[origin=c]{90}{\textit{VLM}}}} & \rev{CONCH v1.5} & \rev{.831} & \rev{.745} & \rev{.742} & \rev{.669} & \rev{.866} & \rev{.780} & \rev{.852} & \rev{.719} & \rev{\textbf{.776}} \\
 & \rev{CONCH} & \rev{.770} & \rev{.680} & \rev{.681} & \rev{.584} & \rev{.853} & \rev{.830} & \rev{.786} & \rev{.715} & \rev{\textbf{.737}} \\
 & \rev{BiomedCLIP} & \rev{.686} & \rev{.528} & \rev{.719} & \rev{.633} & \rev{.720} & \rev{.630} & \rev{.727} & \rev{.525} & \rev{\textbf{.646}} \\
 & \rev{PLIP} & \rev{.608} & \rev{.609} & \rev{.689} & \rev{.633} & \rev{.671} & \rev{.635} & \rev{.691} & \rev{.597} & \rev{\textbf{.642}} \\
 & \rev{CLIP ViT-B/32$^\dagger$} & \rev{.564} & \rev{.611} & \rev{.653} & \rev{.543} & \rev{.668} & \rev{.496} & \rev{.563} & \rev{.555} & \rev{\textbf{.582}} \\
\midrule
& \rev{\textbf{Vision mean}} & \textbf{.660} & \textbf{.620} & \textbf{.640} & \textbf{.532} & \textbf{.733} & \textbf{.627} & \textbf{.686} & \textbf{.616} & \textbf{.639} \\
& \rev{\textbf{VLM mean}} & \rev{\textbf{.692}} & \rev{\textbf{.635}} & \rev{\textbf{.697}} & \rev{\textbf{.612}} & \rev{\textbf{.756}} & \rev{\textbf{.674}} & \rev{\textbf{.724}} & \rev{\textbf{.622}} & \rev{\textbf{.677}} \\
\bottomrule
\end{tabular}
\end{table}

\subsection{Accessibility decomposition control}
\label{app:decomp}

Restricting the broad benchmark to the same eight factors leaves the decomposition nearly
unchanged: $76.9\%$ factor, $14.7\%$ encoder and $8.4\%$ interaction variation, against
$76.9\%$, $14.5\%$ and $8.6\%$ over all 23 factors (Table~\ref{tab:decomp}). The larger
interaction under explicit polarity is therefore associated with the evaluation setting
rather than with the number of factors.

\section{Additional factor-sensitivity results}
\label{app:intervention}

\subsection{Experimental setup}
\label{app:cohort}

The VisioMel cohort
\citep{visiomel2025} contains $1{,}741$ slides: $309$ relapse-positive ($17.7\%$), $371$
ulceration-positive ($21.3\%$), and $540$ with Breslow thickness $\geq 2$mm ($31.0\%$). All
three endpoints are treated as binary classification tasks using the same stratified
five-fold partition. Relapse is the recorded relapse outcome, ulceration is the recorded
presence of ulceration, and Breslow is defined as thickness $\geq 2$mm.

\begin{revblock}
TCGA COAD and READ provide lymphatic-invasion and nodal-status labels. Eligible slides have
the endpoint label, tissue coordinates and features for all 21 encoders. Five folds are
assigned by patient, stratified by joint endpoint labels, and shared across endpoints and
seeds. Slides inherit their patient's labels and fold. Pooled analyses use a separate
partition of the combined cohorts.
\end{revblock}

Every task uses the same architecture and hyperparameters: gated-attention ABMIL with hidden
width 256, attention dimension 128 and dropout 0.25, trained for 30 epochs with AdamW
($10^{-4}$ learning rate, $10^{-5}$ weight decay) and weighted binary cross-entropy with
$\mathrm{pos\_weight} = n_{-}/n_{+}$. Models are evaluated out of fold by ROC AUC using the
same stratified five-fold partition for every encoder and task, and each model is trained
with three random seeds that vary only initialization and batch order. \rev{The colorectal
settings use the same architecture, training and erasure procedure, with erasers fitted on
each cohort's training-fold patches.}

For each encoder and polarity-eligible factor, we fit the factor direction $w$ on
literature panels: it is the present-versus-absent logistic probe direction of
Section~\ref{sec:probe}, held fixed thereafter. Writing $z = w^{\top}x$ for the factor score of a patch embedding $x$, we remove
factor-associated linear information with LEACE \citep{belrose2023leace},
\[
r(x) = x - W^{+}P_{W\Sigma_{xz}}W(x-\mu), \qquad W = \Sigma_{xx}^{-1/2},
\]
where $P_{W\Sigma_{xz}}$ is the orthogonal projection onto the column space of
$W\Sigma_{xz}$ and $W^{+}$ is the pseudoinverse of $W$, estimating $\mu$, $\Sigma_{xx}$ and $\Sigma_{xz}$ from VisioMel patch representations of
that fold's training slides only, sampling 128 patches per slide, and applying the resulting
transformation to the held-out patches of the fold. Because $z$ is linear in $x$ we have
$\Sigma_{xz} = \Sigma_{xx}w$, so the eraser is rank one and, at full strength, satisfies
$\mathrm{Cov}(r(x), z) = 0$: the linear factor score $z$ is removed from the transformed
representation. This guarantee concerns the prespecified score $z$; how much linearly
recoverable information about the factor \emph{label} survives is an empirical question,
measured by re-fitting a probe after erasure in Appendix~\ref{app:controls}.

The encoder and every downstream model parameter remain fixed during intervention, and no
patch is removed from the bag. Attention is recomputed on the erased representations, so the
reported effect includes the resulting change in attention weights.

We report factor sensitivity as the signed change
$\Delta\mathrm{AUC} = \mathrm{AUC}_{\mathrm{original}} - \mathrm{AUC}_{\mathrm{erased}}$,
so a positive value means performance decreases once the factor is removed and a negative
value means it increases. Every sensitivity reported in this paper is signed, including the
\emph{above random} and \emph{top factor} columns of Table~\ref{tab:factor_downstream};
absolute values enter only in the random-direction band of Appendix~\ref{app:controls}.

\subsection{Intervention validation}
\label{app:controls}

Each intervention is matched by a random-direction control. For every fold we draw five
directions i.i.d.\ from a standard normal in the whitened coordinate system of the factor
directions, normalize them to unit length, and erase each with the same rank-one operator at
the same strength on the same slides. Because the projection is scale invariant, the control
needs a random direction rather than a matched norm. For an encoder and seed, the
random band is the largest absolute downstream AUC change over those five
directions.

Table~\ref{tab:factor_downstream} uses this band in its last two columns. \emph{Above
random} counts the encoders whose signed factor-removal effect exceeds that encoder's random
band in all three training seeds; \emph{top factor} counts the encoders for which that
factor has the largest seed-averaged signed sensitivity among the eight.

Targeted factor removal reduces linearly recoverable factor information to approximately
chance, while matched random removal leaves it nearly unchanged. Across the 128 \rev{vision-only}
encoder--factor combinations, 119 targeted interventions reduce probe AUC to at most $0.55$,
compared with 18 matched random controls. Matched random removal changes downstream AUC by
at most $0.0021$. Probe performance is re-estimated after erasure to measure residual
linearly recoverable factor information.

\begin{revblock}
\subsection{Nonlinear recovery after erasure}
\label{app:nonlinear}

We test whether a nonlinear classifier recovers the factor label after erasure. On the
literature panels, a linear probe and a one-hidden-layer network of width 64 predict each
factor's present-versus-absent label from the original, factor-erased and random-erased
embeddings. The direction, the eraser and both classifiers are fitted inside each
article-grouped training fold and scored out of fold. Table~\ref{tab:nonlinear} reports the
per-factor AUCs.
\end{revblock}

\begin{table}[H]
\begin{revblock}
\caption{Present-versus-absent AUC from original, factor-erased and random-erased
panel embeddings, averaged within each encoder group. Lin = linear probe, MLP = one hidden layer of width 64.}
\label{tab:nonlinear}
\centering
\scriptsize
\setlength{\tabcolsep}{3pt}
\begin{tabular}{@{}lcccccccccccc@{}}
\toprule
& \multicolumn{4}{c}{\textbf{Original}} & \multicolumn{4}{c}{\textbf{Factor-erased}} & \multicolumn{4}{c}{\textbf{Random-erased}} \\
\cmidrule(lr){2-5}\cmidrule(lr){6-9}\cmidrule(lr){10-13}
& \multicolumn{2}{c}{Vision} & \multicolumn{2}{c}{VLM} & \multicolumn{2}{c}{Vision} & \multicolumn{2}{c}{VLM} & \multicolumn{2}{c}{Vision} & \multicolumn{2}{c}{VLM} \\
\cmidrule(lr){2-3}\cmidrule(lr){4-5}\cmidrule(lr){6-7}\cmidrule(lr){8-9}\cmidrule(lr){10-11}\cmidrule(lr){12-13}
\textbf{Factor} & Lin & MLP & Lin & MLP & Lin & MLP & Lin & MLP & Lin & MLP & Lin & MLP \\
\midrule
Cytologic atypia & 0.660 & 0.680 & 0.692 & 0.726 & 0.501 & 0.590 & 0.535 & 0.612 & 0.657 & 0.674 & 0.687 & 0.706 \\
Mitotic activity & 0.733 & 0.739 & 0.756 & 0.780 & 0.485 & 0.589 & 0.550 & 0.611 & 0.726 & 0.734 & 0.749 & 0.777 \\
Invasive component & 0.640 & 0.625 & 0.697 & 0.648 & 0.505 & 0.573 & 0.544 & 0.611 & 0.638 & 0.608 & 0.699 & 0.618 \\
Tumour necrosis & 0.686 & 0.661 & 0.724 & 0.691 & 0.475 & 0.557 & 0.521 & 0.534 & 0.683 & 0.654 & 0.717 & 0.678 \\
Nuclear pleomorph. & 0.627 & 0.597 & 0.674 & 0.682 & 0.467 & 0.529 & 0.563 & 0.593 & 0.625 & 0.595 & 0.675 & 0.663 \\
Dysplasia & 0.620 & 0.610 & 0.635 & 0.643 & 0.460 & 0.532 & 0.528 & 0.576 & 0.621 & 0.579 & 0.630 & 0.638 \\
Vasculitis & 0.616 & 0.594 & 0.622 & 0.652 & 0.507 & 0.506 & 0.481 & 0.478 & 0.613 & 0.595 & 0.617 & 0.628 \\
Lymphovascular inv. & 0.532 & 0.529 & 0.612 & 0.645 & 0.458 & 0.447 & 0.488 & 0.542 & 0.536 & 0.537 & 0.605 & 0.604 \\
\midrule
\textbf{Mean} & \textbf{0.639} & \textbf{0.629} & \textbf{0.676} & \textbf{0.683} & \textbf{0.482} & \textbf{0.540} & \textbf{0.526} & \textbf{0.570} & \textbf{0.638} & \textbf{0.622} & \textbf{0.672} & \textbf{0.664} \\
\bottomrule
\end{tabular}\par
\end{revblock}
\end{table}

\begin{revblock}
\subsection{Patch deletion and controls}
\label{app:deletion}

We delete the patches with the highest projection onto a factor's polarity direction
and recompute attention and predictions. The control deletes the same number of patches,
each matched to a deleted patch in baseline attention rank. Table~\ref{tab:budgets} reports
the excess change in predicted probability over this control, with intervals from 500 paired
resamples of held-out slides. \rev{The attention-mass gap between the two deleted sets grows
with the budget, from at most $0.003$ at $1\%$ to \vth{$0.099$} at $30\%$, so the control is
tightest at small budgets.}
\end{revblock}

\begin{table}[tb]
\begin{revblock}
\caption{\rev{Deletion at 1 to 30\% of \vth{slide} patches. \emph{Excess} is the extra
probability change, in percentage points, from deleting the highest-scoring patches rather
than the same number of attention-matched ones. \emph{Rel.} is the share of the 168
encoder--factor pairs whose paired case-bootstrap interval excludes zero. \emph{Control} is
the mean absolute attention-mass gap between the two deleted sets.}}
\label{tab:budgets}
\centering
\scriptsize
\setlength{\tabcolsep}{0.8pt}
\begin{tabular}{@{}lrrrrrrrrrrrrrrr@{}}
\toprule
 & \multicolumn{3}{c}{\textbf{1\%}} & \multicolumn{3}{c}{\textbf{5\%}} & \multicolumn{3}{c}{\textbf{10\%}} & \multicolumn{3}{c}{\textbf{20\%}} & \multicolumn{3}{c}{\textbf{30\%}} \\
\cmidrule(lr){2-4}\cmidrule(lr){5-7}\cmidrule(lr){8-10}\cmidrule(lr){11-13}\cmidrule(lr){14-16}
\textbf{Setting} & Excess & Rel. & Control & Excess & Rel. & Control & Excess & Rel. & Control & Excess & Rel. & Control & Excess & Rel. & Control \\
\midrule
Relapse & \vth{0.08} & \vth{100} & \vth{.001} & \vth{0.54} & \vth{99} & \vth{.005} & \vth{1.22} & \vth{99} & \vth{.014} & \vth{2.50} & \vth{100} & \vth{.041} & \vth{3.41} & \vth{99} & \vth{.080} \\
Ulceration & 0.10 & \vth{83} & .002 & \vth{0.55} & \vth{98} & \vth{.010} & \vth{1.09} & \vth{99} & .022 & \vth{2.01} & \vth{98} & .055 & \vth{2.66} & \vth{98} & \vth{.099} \\
Breslow $\geq$2\,mm & 0.11 & \vth{99} & .000 & \vth{0.64} & \vth{99} & \vth{.003} & \vth{1.38} & \vth{99} & .009 & \vth{2.70} & 99 & .032 & \vth{3.62} & 99 & \vth{.067} \\
COAD LVI & \vth{0.17} & \vth{92} & \vth{.003} & \vth{0.61} & \vth{99} & \vth{.009} & \vth{1.00} & \vth{99} & \vth{.015} & \vth{1.58} & \vth{99} & \vth{.030} & \vth{1.93} & \vth{99} & \vth{.052} \\
COAD nodal & \vth{0.11} & \vth{90} & .001 & \vth{0.49} & \vth{98} & .003 & \vth{0.90} & \vth{99} & \vth{.007} & \vth{1.65} & \vth{100} & \vth{.017} & \vth{2.18} & \vth{100} & \vth{.038} \\
READ LVI & \vth{0.07} & \vth{92} & .000 & \vth{0.33} & \vth{94} & .002 & \vth{0.67} & \vth{99} & .004 & \vth{1.25} & \vth{99} & \vth{.010} & \vth{1.63} & \vth{98} & \vth{.021} \\
READ nodal & \vth{0.06} & \vth{95} & \vth{.000} & \vth{0.29} & \vth{95} & \vth{.001} & \vth{0.56} & \vth{96} & \vth{.002} & \vth{1.05} & \vth{98} & \vth{.004} & \vth{1.39} & \vth{98} & \vth{.009} \\
Pooled LVI & \vth{0.12} & \vth{93} & \vth{.002} & \vth{0.46} & \vth{98} & \vth{.006} & 0.80 & \vth{98} & \vth{.011} & \vth{1.29} & \vth{99} & \vth{.023} & \vth{1.59} & \vth{99} & \vth{.045} \\
Pooled nodal & \vth{0.12} & \vth{85} & .002 & \vth{0.47} & \vth{96} & \vth{.007} & \vth{0.83} & \vth{97} & \vth{.013} & \vth{1.45} & \vth{99} & \vth{.029} & \vth{1.91} & \vth{100} & \vth{.055} \\
\bottomrule
\end{tabular}\par
\end{revblock}
\end{table}

\begin{revblock}
\subsection{Factor scorers and validation}
\label{app:scorers}

Each factor scorer is a logistic regression ($C=1$) on standardised panel embeddings,
with caption-asserted positives against the remaining panels after factor-specific ambiguity
exclusions. For UNI2 the held-out macro AUC is $0.786$, against $0.489$--$0.502$ after
permuting labels, and is $0.132$ lower on average when the twelve scorers with enough
explicit absences are evaluated against those absences. The bottleneck logit is
$\ell(x) = b + \sum_f \beta_f \tilde c_f(x)$, where $\tilde c_f(x)$ is the attention-pooled
score for factor $f$.

\rev{The FCB is \vth{$0.033$--$0.087$} AUC below ABMIL for the vision-only encoders and between
\vth{$0.040$} above and \vth{$0.023$} below for the vision--language encoders
(Table~\ref{tab:fcbperf}). For UNI2 on COAD lymphatic invasion, the largest mean absolute
contributions are mitotic activity (\vth{$0.386$} logit units), ulceration (\vth{$0.240$}) and
tumour-infiltrating lymphocytes (\vth{$0.190$}).} Contribution rankings correlate at a median of
\vth{$0.460$} across folds for lymphatic invasion and \vth{$0.566$} for nodal status.
\end{revblock}

\begin{revblock}
\subsection{Accessibility and bottleneck performance}
\label{app:accfcb}

For each setting we correlate, across encoders, broad unrestricted accessibility with
FCB AUC (Table~\ref{tab:accfcb}). Over the 21 encoders the median Spearman correlation is
\vth{$+0.572$}, \vth{$+0.511$} after controlling for the encoder's ABMIL AUC, \rev{and \vth{$+0.542$} after
controlling for encoder type, so the association is not a difference between the vision-only
and vision--language groups}. The FCB scorers are the probes
that define broad accessibility. The three melanoma settings share slides, and the pooled
colorectal settings contain COAD and READ.
\end{revblock}

\begin{table}[htbp]
\caption{Factor sensitivity in AUC percentage points, every encoder and factor.}
\label{tab:sensitivity_full}
\centering
\small
\begin{tabular}{@{}lccccccccc@{}}
\toprule
\textbf{Encoder} & \textbf{AUC} & Cyt. & Dysp. & Inv. & LVI & Mit. & Pleo. & Necr. & Vasc. \\
\midrule
Midnight-12k & 0.804 & 0.44 & 0.01 & 0.05 & 1.15 & 0.46 & 0.46 & 0.30 & 0.32 \\
UNI2 & 0.798 & 1.51 & 0.12 & 0.13 & 0.22 & 0.11 & 0.15 & -0.09 & -0.05 \\
Virchow & 0.797 & 0.29 & -0.06 & -0.07 & 0.24 & 0.06 & 0.10 & -0.16 & 0.10 \\
Virchow2 & 0.797 & 0.19 & 0.07 & -0.24 & 0.02 & 0.15 & 0.71 & -0.17 & 0.34 \\
Lunit ViT-S/8 & 0.796 & 0.46 & 0.91 & 0.36 & 1.77 & 1.19 & 0.81 & 0.24 & 1.08 \\
H-optimus-0 & 0.795 & 0.07 & 0.03 & 0.57 & 0.21 & 0.09 & -0.03 & -0.01 & -0.01 \\
Phikon-v2 & 0.795 & 0.20 & 0.04 & 0.15 & 0.08 & 2.87 & 0.40 & 0.06 & 0.28 \\
DINOv3 & 0.791 & 0.40 & 0.28 & 0.28 & 0.16 & 0.42 & 0.05 & 0.72 & 0.19 \\
Prov-GigaPath & 0.788 & 0.04 & 0.17 & 0.58 & 0.74 & 1.86 & -0.00 & 0.14 & 0.16 \\
kaiko ViT-B/8 & 0.788 & 0.39 & -0.00 & -0.11 & 0.81 & 0.58 & -0.04 & -0.05 & 0.17 \\
kaiko ViT-S/8 & 0.787 & 0.41 & -0.06 & 0.38 & 0.23 & 2.08 & 2.27 & -0.19 & 0.01 \\
kaiko ViT-B/16 & 0.786 & 0.80 & 0.02 & 0.34 & 0.10 & 1.31 & 2.41 & 0.20 & 0.26 \\
ResNet-50 & 0.785 & 0.09 & 0.10 & -0.02 & 0.56 & 0.58 & 0.03 & 0.61 & 0.33 \\
kaiko ViT-S/16 & 0.781 & 1.71 & 0.26 & -0.09 & 0.31 & 0.95 & 0.32 & 1.04 & 0.16 \\
Phikon & 0.781 & 0.92 & -0.31 & 0.86 & -0.02 & 0.39 & -0.16 & -0.07 & 0.11 \\
UNI & 0.777 & 1.16 & -0.19 & 0.97 & 0.30 & 0.43 & -0.06 & -0.03 & 0.01 \\
\midrule
\rev{\textbf{Vision-only mean}} & \textbf{0.790} & \textbf{0.57} & \textbf{0.09} & \textbf{0.26} & \textbf{0.43} & \textbf{0.85} & \textbf{0.46} & \textbf{0.16} & \textbf{0.22} \\
\midrule
\rev{CONCH v1.5} & \rev{0.804} & \rev{1.20} & \rev{0.07} & \rev{-0.11} & \rev{0.06} & \rev{0.37} & \rev{0.02} & \rev{0.05} & \rev{2.18} \\
\rev{CONCH} & \rev{0.804} & \rev{0.87} & \rev{0.16} & \rev{0.72} & \rev{1.65} & \rev{2.09} & \rev{0.66} & \rev{0.42} & \rev{0.10} \\
\rev{PLIP} & \rev{0.791} & \rev{0.12} & \rev{0.17} & \rev{0.04} & \rev{-0.05} & \rev{0.86} & \rev{-0.08} & \rev{0.57} & \rev{-0.07} \\
\rev{BiomedCLIP} & \rev{0.790} & \rev{1.11} & \rev{0.38} & \rev{0.50} & \rev{0.49} & \rev{2.31} & \rev{-0.06} & \rev{0.18} & \rev{0.06} \\
\rev{CLIP ViT-B/32$^\dagger$} & \rev{0.783} & \rev{0.13} & \rev{0.07} & \rev{-0.09} & \rev{0.04} & \rev{0.32} & \rev{0.36} & \rev{0.04} & \rev{-0.00} \\
\midrule
\rev{\textbf{Vision--language mean}} & \rev{\textbf{0.794}} & \rev{\textbf{0.69}} & \rev{\textbf{0.17}} & \rev{\textbf{0.21}} & \rev{\textbf{0.44}} & \rev{\textbf{1.19}} & \rev{\textbf{0.18}} & \rev{\textbf{0.25}} & \rev{\textbf{0.45}} \\
\bottomrule
\end{tabular}
\end{table}

\begin{table}[htbp]
\begin{revblock}
\caption{Rank correlation across the 21 encoders between broad unrestricted
accessibility and bottleneck AUC, in each of the nine settings. The partial correlations
control for the encoder's ABMIL AUC and for encoder type (vision-only or
vision--language).}
\label{tab:accfcb}
\centering
\scriptsize
\setlength{\tabcolsep}{3pt}
\begin{tabular}{@{}lccccccccc@{}}
\toprule
& \multicolumn{3}{c}{\textbf{VisioMel}} & \multicolumn{2}{c}{\textbf{COAD}} & \multicolumn{2}{c}{\textbf{READ}} & \multicolumn{2}{c}{\textbf{Pooled}} \\
\cmidrule(lr){2-4}\cmidrule(lr){5-6}\cmidrule(lr){7-8}\cmidrule(lr){9-10}
\textbf{Comparison} & Relapse & Ulcer. & Breslow & LVI & Nodal & LVI & Nodal & LVI & Nodal \\
\midrule
Accessibility vs bottleneck & \vth{$+0.633$} & \vth{$+0.735$} & \vth{$+0.750$} & \vth{$+0.500$} & \vth{$+0.535$} & \vth{$+0.494$} & \vth{$+0.513$} & \vth{$+0.606$} & \vth{$+0.572$} \\
Partial, given ABMIL AUC & \vth{$+0.586$} & \vth{$+0.675$} & \vth{$+0.667$} & \vth{$+0.496$} & \vth{$+0.479$} & \vth{$+0.494$} & \vth{$+0.511$} & \vth{$+0.607$} & \vth{$+0.429$} \\
\rev{Partial, given encoder type} & \rev{\vth{$+0.575$}} & \rev{\vth{$+0.703$}} & \rev{\vth{$+0.722$}} & \rev{\vth{$+0.436$}} & \rev{\vth{$+0.530$}} & \rev{\vth{$+0.450$}} & \rev{\vth{$+0.455$}} & \rev{\vth{$+0.602$}} & \rev{\vth{$+0.542$}} \\
\midrule
Accessibility vs ABMIL & \vth{$+0.295$} & \vth{$+0.417$} & \vth{$+0.464$} & \vth{$+0.252$} & \vth{$+0.359$} & \vth{$+0.050$} & \vth{$+0.086$} & \vth{$+0.012$} & \vth{$+0.519$} \\
\bottomrule
\end{tabular}\par
\end{revblock}
\end{table}

\subsection{Full factor-sensitivity results}
\label{app:sensfull}

Table~\ref{tab:sensitivity_full} reports seed-averaged changes in relapse AUC, in
percentage points, for every encoder--factor pair.

\subsection{Sensitivity-profile reproducibility}
\label{app:seeds}

Across training seeds, sensitivity profiles from the same encoder correlate at
Spearman $\rho = 0.861 \pm 0.013$, compared with $\rho = 0.186 \pm 0.018$ across encoders at
fixed seed.
Encoder--factor interaction accounts for $63.1\%$ of sensitivity variance, while
downstream-training seed accounts for $0.2\%$ (Table~\ref{tab:reproducibility}).

The case-level analysis uses a per-slide effect rather than a cohort-level one. For a given
encoder, factor and seed, the effect on slide $i$ is the standardized absolute change in its
relapse logit,
$|\ell_i^{\mathrm{base}} - \ell_i^{\mathrm{erased}}| / \mathrm{sd}(\ell^{\mathrm{base}})$,
with the standard deviation taken over all $1{,}741$ slides of that run. The most affected
cases are the top decile under this quantity ($k = 174$ slides). We report the Jaccard
similarity between two such sets: within a factor across seed pairs, and between factor
pairs at fixed seed. For two independent sets of size $k$ drawn from $n$ slides,
$(k^{2}/n)/(2k - k^{2}/n) = 0.053$ is an approximation to the expected Jaccard, taking the
ratio of the expected intersection to the expected union; it is the chance value quoted in
Section~\ref{sec:encoders}.

\begin{table}[H]
\caption{Reproducibility and variance decomposition of factor sensitivity\rev{, by
encoder group}.}
\label{tab:reproducibility}
\centering
\small
\begin{tabular}{@{}lcc@{}}
\toprule
\textbf{Quantity} & \rev{\textbf{Vision-only}} & \rev{\textbf{Vision--language}} \\
\midrule
Same encoder, different seeds & $0.861 \pm 0.013$ & \rev{$0.854 \pm 0.031$} \\
Different encoders, same seed & $0.186 \pm 0.018$ & \rev{$0.258 \pm 0.050$} \\
\midrule
Encoder $\times$ factor & $63.1\%$ & \rev{$51.8\%$} \\
Factor & $16.8\%$ & \rev{$25.0\%$} \\
Encoder & $14.6\%$ & \rev{$16.8\%$} \\
Downstream-training seed & $0.2\%$ & \rev{$0.9\%$} \\
Residual & $5.3\%$ & \rev{$5.5\%$} \\
\bottomrule
\end{tabular}
\end{table}

\begin{figure}[p]
\centering
\vthfig{\includegraphics[width=\revfigwidth,height=0.80\textheight,keepaspectratio]{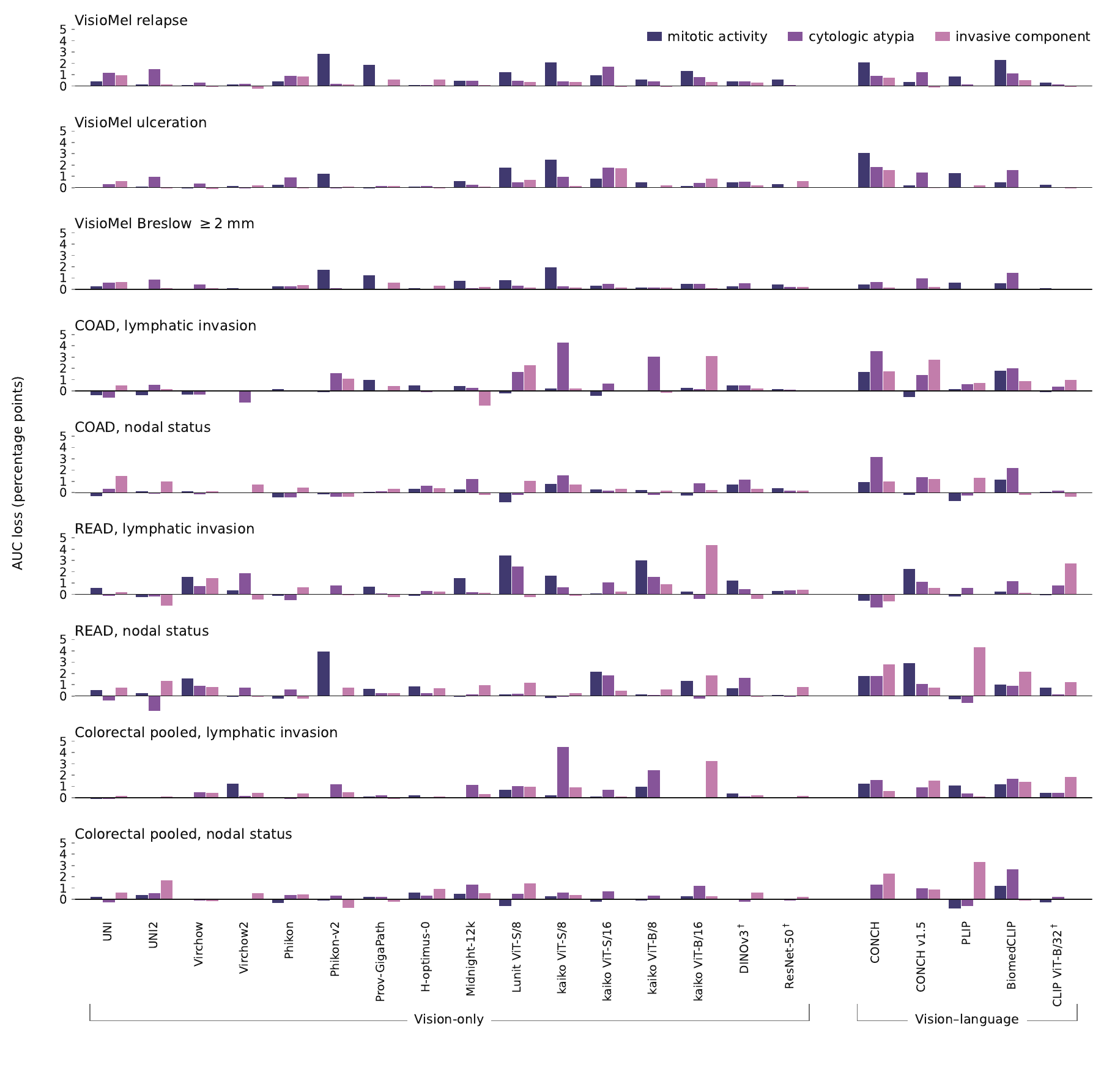}}
\caption{\rev{Factor-guided erasure across all 21 encoders and all nine settings, one shared scale.}}
\label{fig:sec5erasure}
\end{figure}

\begin{revblock}
\subsection{Sensitivity across the nine settings}
\label{app:ninesettings}

Table~\ref{tab:erasuregrid} reports the mean AUC loss for the five most affected
factors in each cohort, averaged over that cohort's endpoints, and
Figure~\ref{fig:sec5erasure} shows three factors across all nine settings. For the same
encoder and setting, eight-factor profiles correlate at $\vth{0.730} \pm \vth{0.275}$ across seeds
($\vth{0.865} \pm \vth{0.117}$ in melanoma and $\vth{0.662} \pm \vth{0.305}$ in the colorectal cohorts). Erasing the
lymphovascular-invasion direction changes lymphatic-invasion AUC by a median of \vth{$0.0077$} in
COAD and \vth{$0.0028$} in READ.
\end{revblock}

\begin{table}[tb]
\begin{revblock}
\caption{Mean AUC loss in percentage points after factor-guided LEACE erasure, for the
five most affected factors in each cohort. Bold marks the largest value in each column.
Mit: mitotic activity; Aty: cytologic atypia; Ple: nuclear pleomorphism; Inv: invasive
component; Nec: tumour necrosis; Dys: dysplasia; Vas: vasculitis; LVI: lymphovascular
invasion.}
\label{tab:erasuregrid}
\centering
\scriptsize
\setlength{\tabcolsep}{3pt}
\begin{tabular}{@{}llrrrrrrrrrrrrrrr@{}}
\toprule
 &  & \multicolumn{5}{c}{\textbf{VisioMel}} & \multicolumn{5}{c}{\textbf{COAD}} & \multicolumn{5}{c}{\textbf{READ}} \\
\cmidrule(lr){3-7}\cmidrule(lr){8-12}\cmidrule(lr){13-17}
\textbf{Type} & \textbf{Encoder} & Mit & Aty & Ple & \vth{LVI} & \vth{Nec} & Aty & \vth{LVI} & \vth{Inv} & \vth{Vas} & \vth{Dys} & LVI & \vth{Mit} & Inv & Nec & \vth{Aty} \\
\midrule
\multirow{16}{*}{\rotatebox[origin=c]{90}{\textit{Vision}}} & UNI & 0.2 & 0.7 & 0.0 & \vth{0.2} & \vth{0.2} & \vth{-0.1} & \vth{0.1} & \vth{1.0} & \vth{0.1} & \vth{0.8} & \vth{0.8} & \vth{0.6} & \vth{0.5} & \vth{0.5} & \vth{-0.2} \\
 & UNI2 & \vth{0.1} & \vth{1.1} & 0.3 & \vth{0.1} & \vth{0.0} & \vth{0.2} & \vth{-0.1} & \vth{0.6} & \vth{0.5} & \vth{-0.1} & -0.2 & \vth{0.0} & \vth{0.2} & \vth{0.8} & \vth{-0.8} \\
 & Virchow & 0.0 & \vth{0.4} & 0.1 & \vth{0.3} & \vth{0.0} & -0.2 & \vth{0.1} & \vth{0.0} & \vth{0.8} & \vth{0.6} & -0.3 & \vth{1.5} & \vth{1.1} & \vth{3.2} & \vth{0.8} \\
 & Virchow2 & \vth{0.1} & 0.1 & \vth{0.7} & \vth{0.1} & \vth{-0.1} & \vth{-0.5} & \vth{1.1} & \vth{0.4} & \vth{0.7} & \vth{-0.1} & 0.8 & \vth{0.1} & \vth{-0.2} & -0.2 & \vth{1.3} \\
 & Phikon & \vth{0.3} & \vth{0.7} & \vth{-0.1} & \vth{0.1} & \vth{0.0} & \vth{-0.2} & \vth{-0.1} & \vth{0.2} & \vth{0.0} & \vth{0.5} & \vth{-0.2} & \vth{-0.2} & \vth{0.2} & \vth{0.0} & \vth{0.0} \\
 & Phikon-v2 & \vth{2.0} & 0.1 & \vth{0.5} & \vth{0.1} & \vth{0.0} & \vth{0.6} & \vth{0.1} & \vth{0.4} & \vth{-0.1} & \vth{0.5} & \vth{2.0} & \vth{2.0} & \vth{0.3} & \vth{0.4} & \vth{0.4} \\
 & Prov-GigaPath & \vth{1.0} & 0.1 & \vth{0.1} & \vth{0.4} & \vth{0.1} & \vth{0.1} & \vth{-0.3} & \vth{0.4} & \vth{-0.1} & \vth{-0.3} & \vth{1.5} & \vth{0.7} & \vth{0.0} & \vth{0.7} & \vth{0.1} \\
 & H-optimus-0 & 0.1 & \vth{0.1} & \vth{0.0} & \vth{0.1} & \vth{0.0} & \vth{0.3} & \vth{0.1} & \vth{0.2} & \vth{0.5} & \vth{-0.3} & -0.1 & \vth{0.4} & \vth{0.5} & \vth{-0.6} & \vth{0.3} \\
 & Midnight-12k & 0.6 & \vth{0.3} & \vth{0.5} & \vth{1.3} & \vth{0.2} & \vth{0.7} & \vth{0.1} & \vth{-0.8} & \vth{0.0} & \vth{0.0} & \vth{0.9} & \vth{0.7} & \vth{0.6} & \vth{0.6} & \vth{0.2} \\
 & Lunit ViT-S/8 & \vth{1.3} & \vth{0.4} & 1.0 & \textbf{\vth{1.4}} & \vth{0.5} & \vth{0.7} & \vth{1.1} & \vth{1.7} & \vth{0.2} & \vth{0.1} & \textbf{\vth{2.9}} & \vth{1.8} & \vth{0.5} & \vth{0.2} & \vth{1.3} \\
 & kaiko ViT-S/8 & \textbf{\vth{2.2}} & \vth{0.5} & \vth{1.4} & \vth{0.1} & \vth{0.0} & \vth{2.9} & \vth{0.5} & \vth{0.5} & \textbf{\vth{2.4}} & \vth{0.0} & \vth{1.9} & \vth{0.7} & \vth{0.1} & \vth{2.2} & \vth{0.3} \\
 & kaiko ViT-S/16 & \vth{0.7} & \vth{1.3} & \vth{0.3} & \vth{0.1} & \textbf{\vth{1.5}} & \vth{0.4} & \vth{0.7} & \vth{0.2} & \vth{0.0} & \vth{0.9} & \vth{2.0} & \vth{1.1} & \vth{0.4} & \textbf{\vth{3.3}} & \textbf{\vth{1.4}} \\
 & kaiko ViT-B/8 & \vth{0.4} & \vth{0.2} & \vth{0.4} & \vth{0.5} & \vth{0.1} & \vth{1.4} & \vth{1.0} & \vth{0.0} & \vth{1.5} & \textbf{\vth{1.4}} & \vth{2.0} & \vth{1.6} & \vth{0.7} & \vth{0.3} & \vth{0.8} \\
 & kaiko ViT-B/16 & \vth{0.6} & \vth{0.6} & \textbf{\vth{1.7}} & \vth{0.1} & \vth{0.2} & \vth{0.5} & \vth{-0.1} & \vth{1.7} & \vth{0.1} & \vth{0.2} & \vth{0.2} & \vth{0.8} & \textbf{\vth{3.1}} & 0.7 & \vth{-0.3} \\
 & DINOv3$^\dagger$ & \vth{0.4} & \vth{0.5} & \vth{0.0} & \vth{0.2} & \vth{0.5} & \vth{0.8} & \vth{1.7} & \vth{0.3} & \vth{0.3} & \vth{-0.1} & \vth{0.6} & \vth{0.9} & \vth{-0.2} & \vth{-0.1} & \vth{1.0} \\
 & ResNet-50$^\dagger$ & \vth{0.4} & \vth{0.1} & 0.2 & \vth{0.9} & \vth{0.7} & \vth{0.2} & \vth{0.3} & \vth{0.1} & \vth{0.4} & \vth{0.3} & \vth{0.2} & \vth{0.2} & \vth{0.6} & \vth{0.1} & \vth{0.2} \\
\midrule
\rev{\multirow{5}{*}{\rotatebox[origin=c]{90}{\textit{VLM}}}} & \rev{CONCH} & \rev{\vth{1.9}} & \rev{\vth{1.1}} & \rev{\vth{0.7}} & \rev{\vth{0.8}} & \rev{\vth{1.0}} & \rev{\textbf{\vth{3.3}}} & \rev{\vth{2.2}} & \rev{\vth{1.3}} & \rev{\vth{0.9}} & \rev{\vth{1.3}} & \rev{\vth{-0.3}} & \rev{\vth{0.6}} & \rev{\vth{1.1}} & \rev{0.8} & \rev{\vth{0.3}} \\
 & \rev{CONCH v1.5} & \rev{\vth{0.2}} & \rev{\vth{1.2}} & \rev{\vth{0.3}} & \rev{\vth{0.1}} & \rev{\vth{0.0}} & \rev{\vth{1.4}} & \rev{\textbf{\vth{4.2}}} & \rev{\textbf{\vth{2.0}}} & \rev{\vth{0.8}} & \rev{\vth{0.9}} & \rev{\vth{1.8}} & \rev{\textbf{\vth{2.6}}} & \rev{\vth{0.7}} & \rev{\vth{0.4}} & \rev{\vth{1.1}} \\
 & \rev{PLIP} & \rev{\vth{0.9}} & \rev{\vth{0.1}} & \rev{0.1} & \rev{\vth{0.2}} & \rev{\vth{0.9}} & \rev{\vth{0.2}} & \rev{\vth{-0.3}} & \rev{\vth{1.0}} & \rev{\vth{-0.1}} & \rev{\vth{1.2}} & \rev{\vth{0.2}} & \rev{\vth{-0.2}} & \rev{\vth{2.2}} & \rev{\vth{-0.1}} & \rev{\vth{0.0}} \\
 & \rev{BiomedCLIP} & \rev{\vth{1.1}} & \rev{\textbf{\vth{1.4}}} & \rev{\vth{0.0}} & \rev{\vth{0.4}} & \rev{\vth{0.3}} & \rev{2.1} & \rev{\vth{0.3}} & \rev{\vth{0.3}} & \rev{\vth{0.6}} & \rev{\vth{-0.3}} & \rev{\vth{1.2}} & \rev{\vth{0.6}} & \rev{\vth{1.1}} & \rev{\vth{0.1}} & \rev{\vth{1.0}} \\
 & \rev{CLIP ViT-B/32$^\dagger$} & \rev{\vth{0.2}} & \rev{\vth{0.1}} & \rev{\vth{0.4}} & \rev{\vth{0.0}} & \rev{\vth{0.1}} & \rev{\vth{0.3}} & \rev{\vth{0.4}} & \rev{\vth{0.3}} & \rev{\vth{0.2}} & \rev{\vth{0.5}} & \rev{\vth{0.1}} & \rev{\vth{0.3}} & \rev{\vth{2.0}} & \rev{\vth{0.4}} & \rev{\vth{0.5}} \\
\bottomrule
\end{tabular}\par
\end{revblock}
\end{table}

\begin{revblock}
\subsection{Resampling the literature}
\label{app:bootstrapart}

We resample the $5{,}932$ source articles with replacement 20 times, refit each
polarity direction and its erasers, and re-evaluate VisioMel relapse with the downstream
predictors fixed. Across resamples, the standard deviation of the encoder-averaged AUC loss
is $0.14$--$0.33$ percentage points across factors. The sign of the encoder contrast is
preserved in 20/20 resamples for mitotic activity between Phikon-v2 and Phikon, 19/20 for
cytologic atypia between UNI2 and UNI, 18/20 for invasive component between UNI2 and UNI,
and 12/20 for mitotic activity between Virchow2 and Virchow.
\end{revblock}

\subsection{Cross-task factor-profile similarity}
\label{app:crosstask}

\begin{figure}[H]
\centering
\revfig{\includegraphics[width=\revfigwidth]{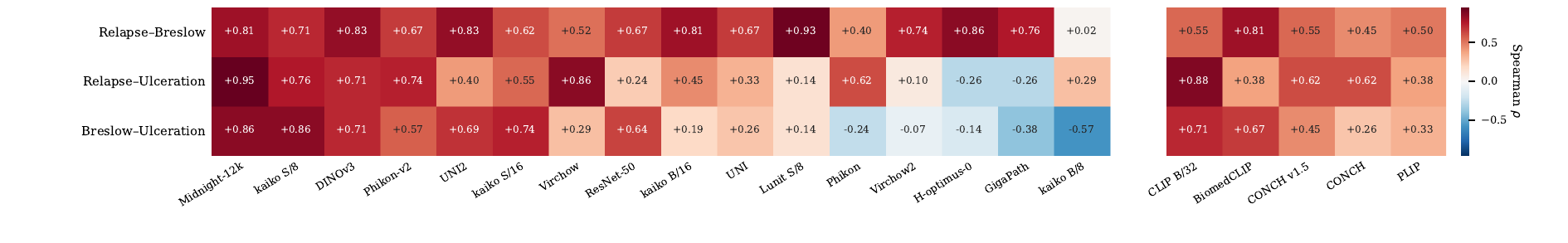}}
\caption{Cross-task factor-profile similarity for each encoder and task pair.}
\label{fig:crosstask}
\end{figure}

Figure~\ref{fig:crosstask} gives the encoder-level breakdown of the cross-task comparisons
summarized in Section~\ref{sec:disagree}. Relapse and Breslow profiles are the most similar
pair on average, and also the most consistent: they are the closest of the three pairs for
9 of the 16 encoders, and their per-encoder similarities span $0.024$ to $0.929$
(SD $0.219$). Breslow and ulceration are both the least similar on
average and the most variable, spanning $-0.571$ to $0.857$ (SD $0.463$), so the degree of
task dependence is itself encoder-specific. 

\FloatBarrier
\section{Extended sensitivity analysis}
\label{app:extsens}

\subsection{Factor sensitivity differs across encoder representations}
\label{sec:encoders}

Encoders with nearly identical relapse performance can have different factor
sensitivities. UNI2 and Virchow2 reach relapse AUC $0.798$ and $0.797$, yet erasing
cytologic-atypia information costs $1.51$ and $0.19$ percentage points respectively. With
the downstream task, architecture, cohort, data splits, and training procedure fixed,
factor sensitivity varies across encoder--factor pairs. Across the full experiment of 16 encoders $\times$ 8
factors $\times$ 3 training seeds, the encoder--factor interaction explains $63.1\%$ of the
variation in sensitivity, compared with $16.8\%$ for factor identity and $14.6\%$ for the
encoder main effect. Downstream-training seed explains $0.2\%$ of the variance,
indicating that these encoder-specific sensitivity patterns are reproducible across
retraining.

These profiles are reproducible across independent downstream training runs: the
eight-factor sensitivity profiles obtained from the same encoder correlate at Spearman
$\rho = 0.861 \pm 0.013$, whereas profiles from different encoders correlate at only
$\rho = 0.186 \pm 0.018$. Changing
the foundation-model representation therefore alters the sensitivity profile substantially
more than retraining the same downstream predictor.

This reproducibility also holds at the case level. For each factor, the relapse cases most
affected by factor removal are similar across independent retraining runs, overlapping with
Jaccard similarity $0.491$ at the top decile, compared with $0.122$ between different factors
and a chance value of $0.053$ (Figure~\ref{fig:section5}(a)). \rev{For the five
vision--language encoders the corresponding overlaps are $0.447$ and $0.131$; the curves in
Figure~\ref{fig:section5}(a) are computed over all 21 encoders.}

These results show that encoder choice changes the factor-sensitivity profile even under an
otherwise fixed downstream pipeline.

\subsection{The same representation gives different factor sensitivities across tasks}
\label{sec:disagree}

\begin{figure}[tbp]
\centering
\revfig{\includegraphics[width=\revfigwidth]{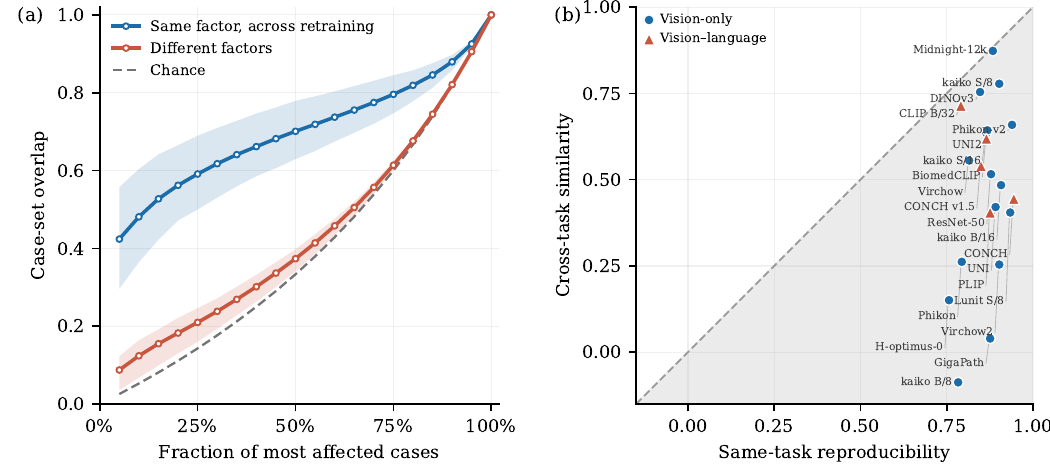}}
\caption{Factor effects reproduce across retraining but change with the task\rev{, all 21
encoders. In (b), circles are vision-only encoders and triangles are vision--language
encoders}.}
\label{fig:section5}
\end{figure}

We next hold the encoder representation fixed and compare factor sensitivity across
downstream tasks. Using the same cohort and the same encoder representations, we repeat the
eight interventions for relapse, Breslow thickness and ulceration prediction. For each
encoder and task, the eight intervention effects form a factor-sensitivity profile; both the
encoder representation and the factor-removal directions are held fixed, and only the
downstream predictor changes. For a fixed encoder, factor-sensitivity profiles are highly
reproducible across independent runs of the same task (mean Spearman $\rho = 0.865$), but
are much less similar across different tasks ($\rho = 0.459$). This pattern holds for all 16
encoders, each of which lies below the $y = x$ line in Figure~\ref{fig:section5}(b).
\rev{For the five vision--language encoders the means are $0.865$ and $0.544$, and all five lie
below the line.} The
downstream task therefore changes the factor-sensitivity profile, even when the
representation and factor directions are fixed.

The extent of this task dependence varies across task pairs. Relapse and Breslow profiles
are most similar on average ($\rho = 0.679$), followed by relapse--ulceration
($\rho = 0.414$) and Breslow--ulceration ($\rho = 0.284$); Appendix
Figure~\ref{fig:crosstask} gives the encoder-level breakdown.

\section{Additional qualitative visualization}
\label{app:visual}

\begin{figure}[p]
\centering
\revfig{\includegraphics[width=\revfigwidth,height=0.88\textheight,keepaspectratio]{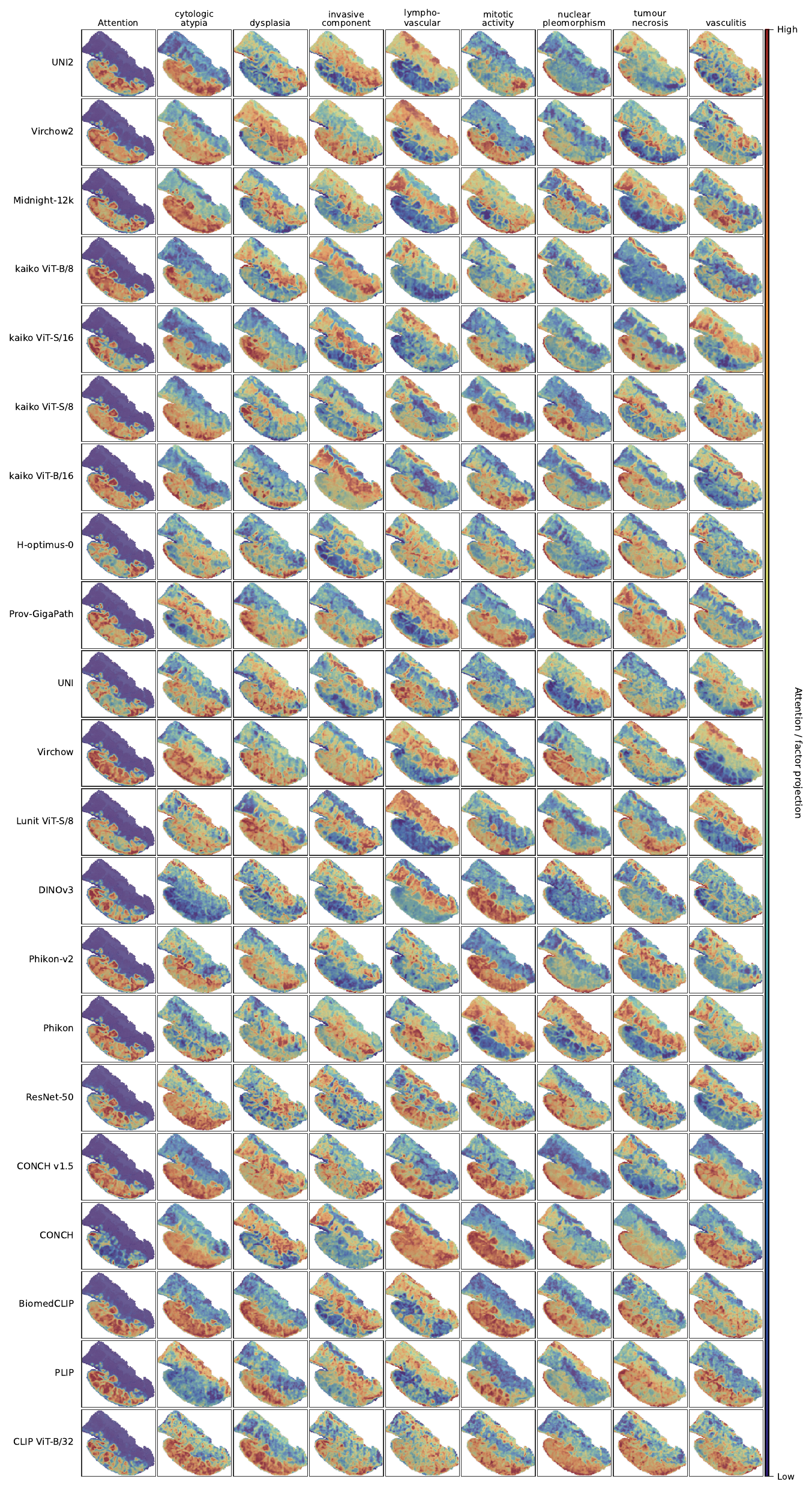}}
\caption{Attention and eight polarity-factor projections, all \rev{21} encoders.}
\label{fig:grid16}
\end{figure}

The paper uses two distinct per-patch factor scores. Figure~\ref{fig:panels} shows
\textbf{retrieval-based factor scores}: the fraction of a patch's nearest literature panels
labelled present for the factor. Figure~\ref{fig:grid16} instead shows
\textbf{factor-direction projections}: the projection of each patch embedding onto that
encoder's corresponding factor direction, the same direction the intervention erases. The
two are not the same quantity and are not directly comparable.

Figure~\ref{fig:grid16} covers all \rev{21} encoders and all eight polarity factors on the same
slide. The same tissue region is shown for
every encoder. Heatmaps are normalized independently; colour intensity should therefore be
interpreted within, rather than across, cells.

\end{document}